\documentclass[10pt,twocolumn,letterpaper]{article}
\usepackage[pagenumbers]{cvpr} % To force page numbers, e.g. for an arXiv version

\usepackage{pifont}
\newcommand{\cmark}{\textcolor{green!60!black}{\ding{51}}}
\newcommand{\xmark}{\textcolor{red!80!black}{\ding{55}}}

\definecolor{cvprblue}{rgb}{0.21,0.49,0.74}
\usepackage[pagebackref,breaklinks,colorlinks,allcolors=cvprblue]{hyperref}
\usepackage{lipsum}
\usepackage{etoolbox}

\newif\ifsuppincluded
\suppincludedtrue
\newcommand{\suppref}[2]{\ifsuppincluded\cref{#1}\else\textcolor{cvprblue}{#2}\fi}
\usepackage[table]{xcolor}
\usepackage{multirow}
\usepackage{etoc}

\usepackage{booktabs,multirow,graphicx}
\usepackage[table]{xcolor}
\definecolor{bestcell}{RGB}{164,194,228}
\definecolor{secondcell}{RGB}{222,234,247}
\definecolor{dsetrow}{RGB}{232,232,232}
\newcommand{\best}[1]{\cellcolor{bestcell}#1}
\newcommand{\second}[1]{\cellcolor{secondcell}#1}
\newcommand{\legendbox}[2]{{\setlength{\fboxsep}{0.75pt}\colorbox{#1}{\vphantom{Bg}\,#2\,}}}
\newcommand{\dsetrow}[1]{\rowcolor{dsetrow}\multicolumn{13}{c}{\textbf{#1}} \\}

\definecolor{rankc}{RGB}{66,133,244}

\newcommand{\paragrapht}[1]{\noindent\textbf{#1}}

\usepackage{xspace}
\newcommand{\ourmodel}{DiFF3R\xspace}
\newcommand{\ourdataset}{Distract3D\xspace}

\def\confName{CVPR}
\def\confYear{2027}

\makeatletter
\patchcmd{\@maketitle}{\vspace*{24pt}}{\vspace*{4pt}}{}{}
\makeatother

\title{DiFF3R: Distractor-Free Feed-Forward 3D Reconstruction\\ via Cross-View Feature Completion}

\author{
Yeji Choi$^{1,3}$ \quad
Paul Hyunbin Cho$^{1}$ \quad
Claire Kim$^{1}$ \quad
Jaewon Min$^{1}$ \quad
Jin Hyeon Kim$^{1}$ \\
Jihye Park$^{2}$ \quad
Hyunhee Park$^{2}$ \quad
Park Min Kyu$^{2}$ \quad
Hyungju Chun$^{2}$ \quad
Jeany Son$^{3}$ \quad
Seungryong Kim$^{1}$ \\[6pt]
$^{1}$KAIST \qquad
$^{2}$Samsung \qquad
$^{3}$POSTECH  \\ 
{\tt \href{https://cvlab-kaist.github.io/DiFF3R}{https://cvlab-kaist.github.io/DiFF3R}}
}

\begin{document}

\etocdepthtag.toc{mainpaper}

\twocolumn[{
\maketitle
\begin{center}
\includegraphics[width=\linewidth]{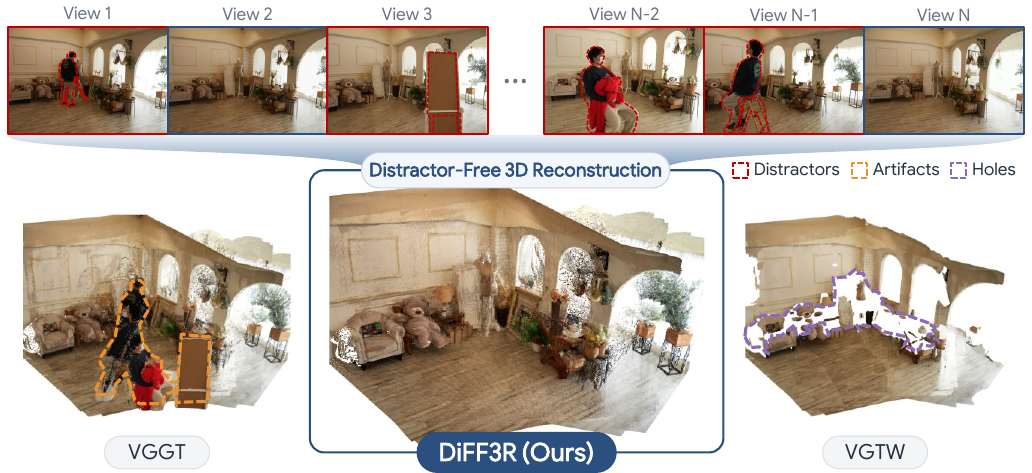}
\vspace{-15pt}
\captionof{figure}{\textbf{Distractor-free feed-forward 3D reconstruction.} 
Given multi-view images with transient distractors, \textbf{\ourmodel} implicitly localizes the distractors without masks and completes the corrupted tokens in the geometric feature space using clean structure from other views.
As a result, it recovers clean geometry, whereas VGGT~\cite{wang2025vggt} reconstructs the distractors as artifacts and VGTW~\cite{pan2026visual_vgtw} leaves holes.
}
\label{fig:teaser}
\end{center}
}]

\begin{abstract}
Distractor-free 3D reconstruction aims to recover static scenes from casually captured images, where transient objects, or distractors, cause occlusions.
Existing approaches filter out distractors, either as outliers during per-scene optimization, which requires dense captures, or as low-confidence regions in feed-forward 3D foundation models.
Such filtering, however, only removes distractors without recovering the static content they occlude, leaving holes in the reconstruction.
We present \textbf{\ourmodel}, a feed-forward framework that approaches distractor-free reconstruction as a completion task, performed directly in the representation space of a 3D foundation model.
Our key insight is that this space inherently supports both identifying the distractor-corrupted tokens and retrieving the occluded content from other views.
\ourmodel learns a flow-matching model that transports the features of each view toward their distractor-free counterparts, requiring no distractor masks at inference.
A novel-view synthesis branch and distractor-aware supervised contrastive loss aid cross-view completion, while token-wise adaptive inference enables efficient sampling.
We also construct \ourdataset, a paired clean-distractor dataset where inserted objects act as transient distractors or as static objects, forcing the model to distinguish them by cross-view consistency.
Experiments on real-world distractor benchmarks demonstrate the effectiveness of \ourmodel.
% Our code and dataset will be released.
\end{abstract}
    
\vspace{-10pt}
\section{Introduction}
\label{sec:intro}

Reconstructing 3D scenes from casually captured images is a fundamental problem in computer vision~\cite{hartley2003multiple, furukawa2010towards, cramariuc2022maplab, rosinol2020kimera, schonberger2016structure, snavely2006photo, keetha2024splatam}, with applications ranging from AR/VR to robotics and digital content creation~\cite{xu2023vr, park2021nerfies, keetha2024splatam}.
In practice, however, the real world is rarely perfectly static, as people, vehicles, or everyday items often occlude parts of the scene.
We refer to such elements as \emph{distractors}: observations that do not belong to the static scene, appearing only temporarily or changing their position across views.
Treating them as part of the scene produces ghosting artifacts and floating structures, known as floaters~\cite{sabour2023robustnerf,ren2024nerf_onthego}, compromising the reliability of the reconstruction.
\emph{Distractor-free} 3D reconstruction addresses this problem by recovering the geometry and appearance of the static scene shared across all views, free of distractors~\cite{martin2021nerf,sabour2023robustnerf,ren2024nerf_onthego,sabour2025spotlesssplats,kulhanek2024wildgaussians}.

To date, distractor-free reconstruction has been approached by \emph{filtering out} distractors, either during per-scene optimization or through confidence estimation in feed-forward models.
Per-scene optimization methods built on NeRF or 3D Gaussian Splatting treat distractors as outliers, either by down-weighting pixels with large photometric residuals~\cite{sabour2023robustnerf} or predicting outlier masks from pre-trained features~\cite{ren2024nerf_onthego,sabour2025spotlesssplats,kulhanek2024wildgaussians}.
Their success, however, hinges on statistics accumulated over many optimization iterations, since a distractor can be told apart only after the static scene has been consistently observed from many viewpoints.
As a result, they require dense captures with known camera poses
and time-consuming per-scene optimization, and degrade substantially under sparse views.

Recent feed-forward 3D foundation models~\cite{wang2024dust3r,wang2025vggt,lin2025depth} regress dense geometry and camera parameters from sparse, unposed images in a single forward pass. Yet, as they are trained predominantly on static scenes, they reconstruct distractors as part of the scene (\cref{fig:teaser}). 
Such artifacts can be suppressed by confidence thresholding, which VGTW~\cite{pan2026visual_vgtw} strengthens by supervising distractors to receive low confidence.
However, confidence-based removal also discards inherently uncertain static points, such as distant or low-texture regions, and leaves holes where the occluded static content is never recovered.
This raises a fundamental question: \textit{can we restore distractor-corrupted observations to their underlying static content by exploiting cross-view consistency, instead of simply excluding them?}

\begin{figure}[t]
  \centering
  \includegraphics[width=\linewidth]{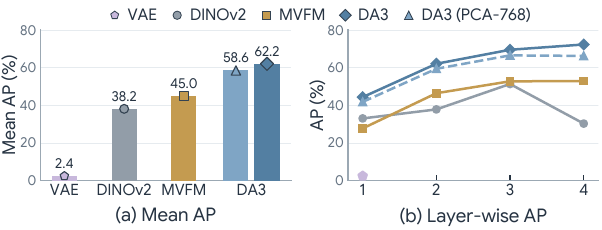}
  \vspace{-15pt}
  \caption{\textbf{Distractor localization from frozen features via linear probing.}
  DA3 features localize distractors more accurately than VAE, DINOv2, and MVFM features, even when reduced to the dimension of DINOv2 via PCA (DA3 (PCA-768)).}
    \label{fig:motivation_probing}\vspace{-10pt}
\end{figure}

In this work, we answer this question by reformulating distractor-free reconstruction as a \emph{completion} problem, which aims to recover the full static scene for every input view by restoring the regions occluded by distractors.
To this end, we propose \textbf{\ourmodel}, a novel feed-forward framework that maps the distractor-corrupted intermediate features of a frozen 3D foundation model to clean features, \ie, those extracted from the same view without distractors.
Our key insight is that its 3D representation space inherently provides the two capabilities this task requires: identifying the tokens that need correction, and retrieving from other views the content needed to restore them.
Since global attention enables the features to encode the geometry shared across views~\cite{wang2025vggt, lin2025depth}, tokens inconsistent with this shared geometry acquire distinctive embeddings, making distractors readily identifiable (\cref{fig:motivation_probing}).
Prior studies have exploited such discrepancies to separate dynamic regions and outlier views from the static scene~\cite{chen2025easi3r,hu2026vggt4d,han2026emergent}.
The same cross-view correspondences make this space effective for synthesizing consistent multi-view content~\cite{kim2026geometry, jang2026repurposing_gld, wang2026complet4r}, so the static content occluded in one view can be retrieved from the others.
Completing features in this space, rather than inpainting each image independently, keeps the restored content consistent across views.

Building on this insight, \ourmodel realizes this mapping with a flow-matching-based~\cite{lipman2022flow} completion network that progressively refines the corrupted features toward their clean counterparts, implicitly localizing distractors without an explicit detection step.
We further introduce a novel-view synthesis branch that synthesizes distractor-free features at unobserved viewpoints, which strengthens cross-view aggregation and suppresses distractors propagated from the input views.
In addition, a distractor-aware supervised contrastive loss pulls completed distractor features toward the clean features of their corresponding scene points and away from the distractor features.
Finally, we introduce token-wise adaptive inference to allocate fewer integration steps to static tokens, which need only minor corrections, reducing inference cost while also improving reconstruction quality by avoiding error accumulation from unnecessary updates.

Learning such completion requires paired observations with and without distractors, which are not publicly available at scale.
Prior work~\cite{bao2024distractor_dggs} overlays segmented 2D objects onto static scenes, yielding composites without realistic lighting, shadows, and occlusions, so a model may learn cues that do not transfer to real distractors.
We therefore construct \textbf{\ourdataset}, a synthetic dataset of pixel-aligned clean-distractor pairs with 3D ground truth, by rendering 3D objects into indoor scenes,  where these effects are physically consistent.
Each inserted object serves either as a static object, consistent across all views, or as a transient distractor, appearing only in a subset of views, so that the model must rely on cross-view consistency rather than appearance to identify distractors.

In summary, our contributions are as follows:
\begin{itemize}
  \item We reformulate distractor-free 3D reconstruction as feature completion and propose \textbf{\ourmodel}, a feed-forward framework that restores distractor-corrupted features in the 3D representation space of a foundation model.
  \item We introduce a novel-view synthesis branch and a distractor-aware supervised contrastive loss that strengthen cross-view completion, together with token-wise adaptive inference that reduces runtime by 3.7$\times$.
  \item We construct \textbf{\ourdataset}, a synthetic clean-distractor paired dataset with static and transient objects, forcing distractor identification through cross-view consistency.
  \item Extensive experiments on RealX3D, NeRF On-the-go, and RobustNeRF show that \ourmodel achieves the best overall reconstruction quality and the lowest trajectory error, recovering the static scene that filtering-based methods leave as holes.
\end{itemize}

\section{Related Work}
\label{sec:rel_work}

\paragrapht{Feed-forward 3D foundation models.}
DUSt3R \cite{wang2024dust3r} showed that dense 3D geometry can be regressed directly from unposed image pairs. Subsequent work extended this paradigm to dense matching \cite{leroy2024grounding} and to joint inference over many views \cite{wang2025vggt, lin2025depth, wang2026pi}, recovering camera poses, depth, and point maps from sparse images in a single forward pass. They rely on cross-view attention trained predominantly on static scenes, which ties the prediction for each view to all others and makes them fragile to transient content: a distractor visible in one view propagates through attention into the geometry and poses of every view. Several works adapt these backbones to dynamic scenes~\cite{zhang2025monst3r, chen2025easi3r}, reconstructing moving objects as part of the scene rather than removing them, and do not recover the content they occlude. RobustVGGT~\cite{han2026emergent} further reports that feed-forward reconstruction models internally down-weight outlier views. We show that an analogous signal exists at the level of individual tokens and exploit it for restoration.

\paragrapht{Distractor-free 3D reconstruction.}
Robust reconstruction from in-the-wild captures has mainly been studied through per-scene optimization, which models transient content explicitly~\cite{martin2021nerf, wang2025desplat} or down-weights and masks it using photometric residuals or pre-trained features~\cite{sabour2023robustnerf, ren2024nerf_onthego, sabour2025spotlesssplats, kulhanek2024wildgaussians, markin2024t, chen20263dgs}, all requiring dense captures and long optimization. Feed-forward models avoid these costs, but RealX3D~\cite{liu2026realx3d} has shown that current models degrade substantially under real-world degradations, including occlusion.
The few feed-forward methods that handle distractors prune Gaussians under predicted masks~\cite{bao2024distractor_dggs}, down-weight distractors through multi-view uncertainty~\cite{mu2026mu}, or discard per-view Gaussians unsupported by other views~\cite{seo2026per}, mostly assuming known camera poses.
Closest to our setting, VGTW~\cite{pan2026visual_vgtw} fine-tunes a feed-forward geometry transformer to separate clean from contaminated features, and filters distractors with a mask head trained on pixel-level annotations.
Common to these methods is that distractors are \emph{excluded}, whereas \ourmodel restores the occluded content from other views without explicit distractor masks.

\paragrapht{Learning in representation spaces.}
Latent generative models typically operate in the compact latent space of a VAE \cite{kingma2013auto, rombach2022high}, which is trained purely for reconstruction. Representation autoencoders (RAEs) \cite{zheng2026diffusion} instead pair a frozen pre-trained representation encoder with a lightweight decoder. They show that semantically rich feature spaces support faster-converging, higher-quality generation. Features of 3D foundation models have likewise proven useful beyond reconstruction. Degraded multi-view inputs can be restored more effectively in this space than in pixel space \cite{kim2026geometry}, and features of unobserved views can be synthesized by aggregating information across views \cite{jang2026repurposing_gld}. These works, however, restore or synthesize entire images or views, so the region to process is known in advance. Distractors corrupt only part of some views, so a model must also decide where to restore.
Building on these works, \ourmodel performs generative completion directly in the feature space of a 3D foundation model using a conditional flow model. We further show that this space is localizable (\cref{sec:method_motivation}), so a single representation supports both localization and completion.

\section{Method}
\label{sec:method}

\begin{figure*}[t]
  \centering
  \includegraphics[width=\linewidth]{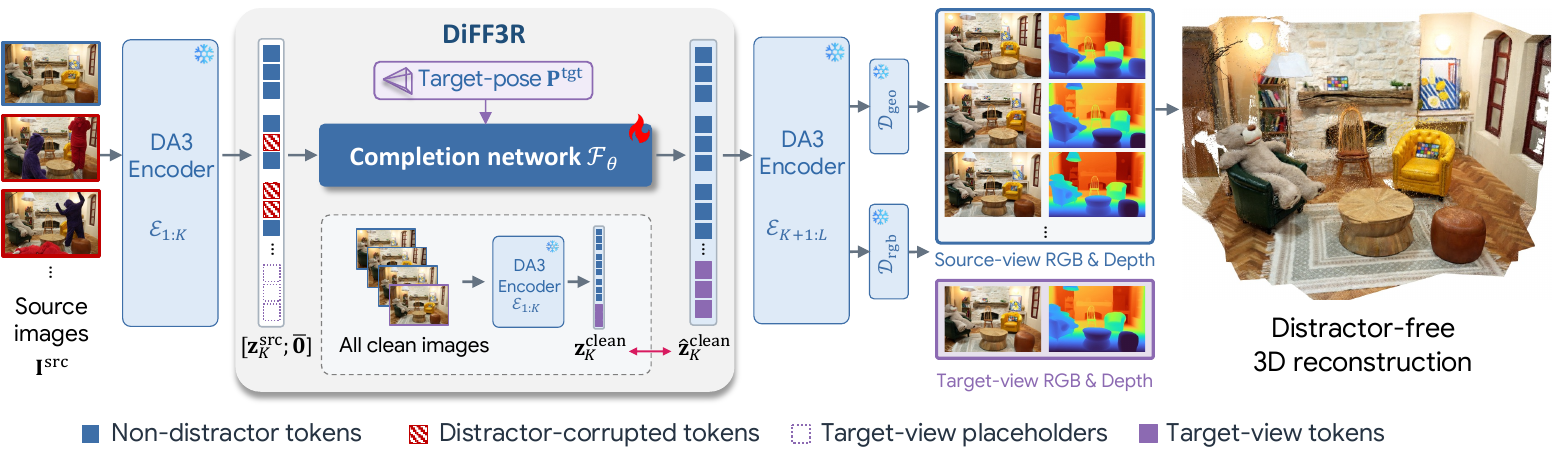}\vspace{-10pt}
\caption{
\textbf{Overview of the \ourmodel framework.}
The completion network $\mathcal{F}_\theta$ operates in the intermediate representation space of a frozen DA3 encoder to recover the static scene hidden behind distractors across views.
Supervised by $\mathbf{z}_K^{\text{clean}}$ extracted from all-clean images, $\mathcal{F}_\theta$ learns to fill in the distractor-corrupted tokens of the source features $\mathbf{z}_K^{\text{src}}$ and to synthesize tokens at the target-view placeholders.
The resulting $\hat{\mathbf{z}}_K^{\text{clean}}$ is then decoded by the frozen DA3 layers, yielding clean geometry and RGB for distractor-free 3D reconstruction.
Since $\mathcal{F}_\theta$ implicitly identifies distractor regions from cross-view correspondences, no distractor masks are required at inference.
}\vspace{-10pt}
    \label{fig:overview}
\end{figure*}

\paragrapht{Motivation.}
\label{sec:method_motivation}
For cross-view feature completion, the representation must not only be rich enough to fill in distractor regions with content retrieved from other views, but also reveal where distractors are, as no masks are available at inference.
Distractors are inconsistent with the static scene across views, so a representation that encodes cross-view correspondences should expose them as violations of this consistency.
3D foundation models such as Depth Anything 3 (DA3)~\cite{lin2025depth} are a natural candidate, inheriting semantic richness from their DINOv2~\cite{oquab2023dinov2} initialization while capturing cross-view correspondences through global attention trained with geometric supervision.
To verify this, we linearly probe frozen features for per-patch distractor masks on held-out scenes, using four layers uniformly sampled across each encoder (\cref{fig:motivation_probing}).
DA3's geometry-aware features localize distractors more accurately than VAE latents~\cite{kingma2013auto}, per-view DINOv2 features, and MVFM~\cite{segre2026multi}, which augments DINOv2 with multi-view adapters.
The same trend holds when DA3 features are reduced to 768 dimensions via PCA to match DINOv2.
We therefore build \ourmodel upon the DA3 feature space, which supports both localizing and completing distractors.

\paragrapht{Task formulation.}
Given an unordered set of $N$ source images $\mathbf{I}^{\text{src}} \in \mathbb{R}^{N \times H \times W \times 3}$, potentially containing transient distractors, and $M$ target camera poses $\mathbf{P}^{\text{tgt}}$, our goal is to reconstruct the 3D geometry of the underlying static scene, $\mathcal{G}=(\mathbf{D},\mathbf{P})$.
Here, $\mathbf{D} \in \mathbb{R}^{V \times H \times W}$ and $\mathbf{P} \in \mathbb{R}^{V \times 9}$ denote the depth maps and camera parameters of all $V = N + M$ views.
The depth maps represent the static surfaces even where occluded by distractors, \ie, content inconsistent across views.
Rather than explicitly detecting distractors, \ourmodel implicitly identifies such inconsistent regions and completes them.
Notably, since the target poses $\mathbf{P}^{\text{tgt}}$ are specified relative to the first source view, \ourmodel requires neither source camera poses nor a global coordinate frame at inference, as in unposed reconstruction.

\subsection{DiFF3R framework}
\paragrapht{Overview.}
As illustrated in \cref{fig:overview}, \ourmodel maps distractor-corrupted features to their clean counterparts within the intermediate representation space of a pretrained feed-forward reconstruction model.
We adopt DA3~\cite{lin2025depth}, which consists of an $L$-layer ViT encoder $\mathcal{E}(\cdot)$ and a DPT-based geometry decoder $\mathcal{D}_{\text{geo}}(\cdot)$ that aggregates features from four intermediate encoder layers.
Specifically, the source images $\mathbf{I}^{\text{src}}$ are first encoded by the DA3 encoder, producing a sequence of latent representations $\mathcal{E}(\mathbf{I}^{\text{src}}) = \{\mathbf{z}_l^{\text{src}}\}_{l=1}^{L}$, where $\mathbf{z}_l^{\text{src}} \in \mathbb{R}^{N \times T \times C}$ consists of $T$ tokens per view, including image patch tokens and a camera token, with $C$ channels.
Among these features, our completion network $\mathcal{F}_\theta(\cdot)$ takes the $K$-th feature $\mathbf{z}_K^{\text{src}}$ as an observation condition, appended with zero placeholders for the unobserved target views, together with the target poses, and predicts clean features for all $V = N + M$ views:
\begin{equation}
  \hat{\mathbf{z}}_K^{\text{clean}} = \mathcal{F}_\theta\big([\mathbf{z}_K^{\text{src}} ; \bar{\mathbf{0}}],\, \mathbf{P}^{\text{tgt}}\big) \in \mathbb{R}^{V \times T \times C},
\end{equation}
where $\bar{\mathbf{0}} \in \mathbb{R}^{M \times T \times C}$ is a zero placeholder, $[\,\cdot\,;\,\cdot\,]$ denotes concatenation along the view dimension, and $\mathbf{P}^{\text{tgt}} \in \mathbb{R}^{M \times 9}$ denotes the camera parameters of the $M$ target views.
These completed clean features are then propagated through the remaining frozen encoder layers $K+1, \dots, L$, and we choose $K$ to precede all layers used by the geometry decoder $\mathcal{D}_{\text{geo}}(\cdot)$ so that geometry is predicted entirely from the completed features.
In parallel, an RGB decoder $\mathcal{D}_{\text{rgb}}(\cdot)$, which shares the architecture of $\mathcal{D}_{\text{geo}}$ and is pretrained by~\cite{kim2026geometry}, decodes the same features into distractor-free images for all $V$ views.
The predicted geometry and images are then combined into a point cloud of the static scene.

\paragrapht{Completion network architecture.}
We implement the velocity field $\mathbf{v}_\theta(\cdot)$ with the DiT$^{\text{DH}}$ architecture~\cite{zheng2026diffusion} built on DDT~\cite{wang2026ddt}, following~\cite{kim2026geometry}, whose wide decoder makes it effective for modeling high-dimensional feature spaces.
The network consists of a condition encoder and a wide velocity decoder, in which successive blocks alternate between frame-wise and global self-attention to aggregate contextual information within and across views. Specifically, frame-wise attention captures spatial structure within each view, while global attention exchanges information across all $V$ views, which allows distractor-occluded tokens to retrieve content from other views and target tokens to aggregate information from the source views.
Source tokens are conditioned on the observation condition $[\mathbf{z}_K^{\text{src}} ; \bar{\mathbf{0}}]$, which is added to the flow state at every step, whereas target tokens are conditioned on the Pl\"ucker rays of their target poses $\mathbf{P}^{\text{tgt}}$~\cite{jang2026repurposing_gld}.
For this conditioning, the Pl\"ucker ray $\mathbf{r}$ of each target patch is projected and added to its input embedding $\mathbf{h}$,
\begin{equation}
  \mathbf{h} \leftarrow \mathbf{h} + \mathbf{W}_{\text{ray}} [\mathbf{r} ; 1],
\end{equation}
where $\mathbf{W}_{\text{ray}}$ is a learned linear projection and $1$ indicates a target view.
As a result, $\mathcal{F}_\theta(\cdot)$ jointly completes the source features and synthesizes the target features through a shared global attention mechanism that aggregates information across views.

% Table 1

\begin{table*}[t!]
  \centering
  \caption{\textbf{Comparison of datasets for distractor-free 3D reconstruction.}
  Resolution denotes the original image resolution.
  $\checkmark$: yes; $\triangle$: partial; $\times$: no.
  $^{\dagger}$Pairs available only for a subset of scenes.}
  \label{tab:data_stat_full}
  \resizebox{\linewidth}{!}{%
  \begin{tabular}{lccccccccc}
    \toprule
    Dataset & Venue & Scenes & Images & Resolution & Paired-GT & Pose & Depth & Point map & Distractor mask \\
    \midrule
    RobustNeRF~\cite{sabour2023robustnerf}
      & CVPR'23 & 4 & 1.6K & $4032\!\times\!3024$
      & $\triangle^{\dagger}$ & $\checkmark$ & $\times$ & $\times$ & $\times$ \\
    NeRF On-the-go~\cite{ren2024nerf_onthego}
      & CVPR'24 & 12 & 2.2K & ${\sim}4032\!\times\!3024$
      & $\times$ & $\checkmark$ & $\times$ & $\times$ & $\times$ \\
    DF3DV-1K~\cite{lu2026df3dv}
      & ECCV'26 & 1K & 89.9K & ${\sim}4032\!\times\!3024$
      & $\times$ & $\checkmark$ & $\times$ & $\times$ & $\times$ \\
    RealX3D-dynamic~\cite{liu2026realx3d}
      & IJCV'26 & 8 & 495 & $7008\!\times\!4672$
      & $\checkmark$ & $\checkmark$ & $\checkmark$ & $\checkmark$ & $\times$ \\
    \midrule
    \textbf{\ourdataset{} (Ours)}
      & -- & 353 & 141.1K & $1024\!\times\!768$
      & $\checkmark$ & $\checkmark$ & $\checkmark$ & $\checkmark$ & $\checkmark$ \\
    \bottomrule
  \end{tabular}%
  }
\end{table*}

\begin{figure}[t]
  \centering
  \includegraphics[width=\linewidth]{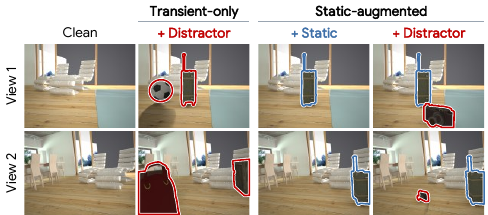}\vspace{-5pt}
  \caption{\textbf{Overview of \ourdataset benchmark construction.}
  In static-augmented samples, the inserted static object is excluded from the distractor mask and must be preserved.
    }\vspace{-10pt}
    \label{fig:dataset_pipeline}
\end{figure}

\paragrapht{Novel-view synthesis branch.}
\ourmodel incorporates a novel-view synthesis (NVS) branch that generates clean features at $M$ target views jointly with the source features, specified only by their poses relative to the first source view.
Since target views have no observations, their features must be obtained entirely through cross-view feature completion, which strengthens the same cross-view retrieval that distractor-occluded regions rely on. Moreover, as target views are supervised only with distractor-free features, the flow matching loss directly suppresses the propagation of distractors from the source views, driving the network to aggregate only cross-view consistent content.
Source-view predictions form a point cloud of the static scene, while target-view predictions provide novel-view synthesis.

\subsection{Training objectives}
\label{sec:method_loss}
During training, we use pixel-aligned clean-distractor image pairs from \ourdataset (\cref{sec:dataset}), where each clean image depicts only the underlying static scene, together with a patch-level distractor mask. 
Neither the clean images nor the masks are required at inference.

\paragrapht{Flow matching loss.}
\label{sec:method_completion}
We formulate feature completion as flow matching~\cite{lipman2022flow} in which the starting distribution is shifted from Gaussian noise to the source features~\cite{kim2026geometry}.
Since distractors occlude only part of each view, most source tokens already lie near their clean counterparts along nearly straight paths~\cite{chen2025regione}, offering a more informative initialization than Gaussian noise.

Specifically, we define the starting features as
\begin{equation}
  \tilde{\mathbf{z}}_K = \big[\, \mathbf{z}_K^{\text{src}} + \sigma \boldsymbol{\epsilon}^{\text{src}} ;\, \boldsymbol{\epsilon}^{\text{tgt}} \,\big] \in \mathbb{R}^{V \times T \times C},
\end{equation}
where $\boldsymbol{\epsilon}^{\text{src}} \in \mathbb{R}^{N \times T \times C}$ and $\boldsymbol{\epsilon}^{\text{tgt}} \in \mathbb{R}^{M \times T \times C}$ are sampled from $\mathcal{N}(\mathbf{0}, \mathbf{I})$, and $\sigma$ controls the perturbation magnitude.
The target $\mathbf{z}_K^{\text{clean}} \in \mathbb{R}^{V \times T \times C}$ denotes the $K$-th features extracted by the frozen DA3 encoder from the clean images of all $V$ views.
Following rectified flow~\cite{liu2022flow}, we construct the interpolated features $\mathbf{z}_K(t) = (1-t)\,\tilde{\mathbf{z}}_K + t\,\mathbf{z}_K^{\text{clean}}$ with $t \sim \mathcal{U}(0,1)$, and train the network $\mathbf{v}_\theta$ to predict the velocity $\mathbf{v}^{*} = \mathbf{z}_K^{\text{clean}} - \tilde{\mathbf{z}}_K$:
\begin{equation}
  \mathcal{L}_{\text{flow}} = \mathbb{E}_{t, \tilde{\mathbf{z}}_K, \mathbf{z}_K^{\text{clean}}} \Big[ \big\| \mathbf{v}_\theta\big(\mathbf{z}_K(t), t, \mathbf{P}^{\text{tgt}}\big) - \mathbf{v}^{*} \big\|_2^2 \Big],
\end{equation}
where we omit the observation condition for brevity.
At inference, the completed features $\hat{\mathbf{z}}_K^{\text{clean}}$ are obtained by integrating the learned velocity field from $\tilde{\mathbf{z}}_K$ to $t = 1$ with an ODE solver.

\paragrapht{Distractor-aware supervised contrastive loss.}
To further encourage cross-view consistency at the feature level, we introduce a supervised contrastive loss~\cite{khosla2020supervised} that promotes similarity between completed features in distractor-occluded regions and clean features at their corresponding 3D scene points, while separating them from the observed distractor features.
Specifically, taking each distractor patch token $a$ as an anchor, we estimate its clean feature with a single Euler step from the current flow state $\mathbf{z}_a(t)$ to $t = 1$,
\begin{equation}
  \mathbf{z}_a^{t \to 1} = \mathbf{z}_a(t) + (1-t)\,\mathbf{v}_{\theta,a},
\end{equation}
where we drop the layer index $K$ hereafter and $\mathbf{v}_{\theta,a}$ is the predicted velocity of token $a$.
We define the positive set $\mathcal{P}_a$ using the clean feature at the same location in the anchor view (self-view positive) and the clean features corresponding to the same 3D point in other source views that are not occluded by distractors (cross-view positives).
We define the negative set $\mathcal{N}_a$ using the observed distractor features across the source views.
The distractor-aware supervised contrastive loss is then given by
\begin{equation}
  \resizebox{0.96\linewidth}{!}{$\displaystyle
  \mathcal{L}_{\text{SupCon}} = -\mathbb{E}_{a} \frac{1}{|\mathcal{P}_a|} \sum_{\mathbf{p} \in \mathcal{P}_a} \log \frac{\exp\big((\mathbf{z}_a^{t \to 1})^{\top} \mathbf{p} / \tau_c\big)}{\sum_{\mathbf{u} \in \mathcal{P}_a \cup \mathcal{N}_a} \exp\big((\mathbf{z}_a^{t \to 1})^{\top} \mathbf{u} / \tau_c\big)}
  $},
\end{equation}
where $\mathbf{p}$ denotes a positive feature and $\mathbf{u}$ denotes any feature in $\mathcal{P}_a \cup \mathcal{N}_a$, similarity is measured by the cosine similarity between $\ell_2$-normalized features, and $\tau_c$ is a temperature.

\begin{figure*}[t]
  \centering
  \includegraphics[width=\linewidth]{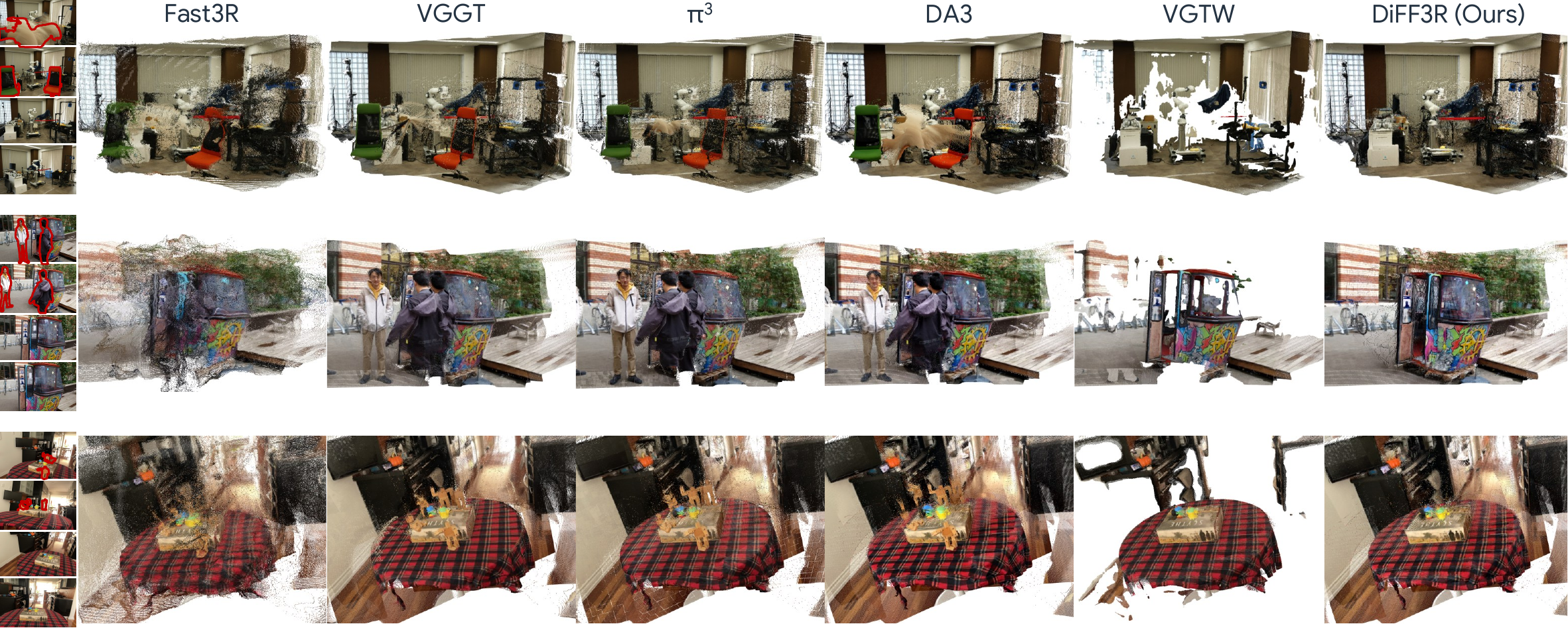}\vspace{-5pt}
  \caption{\textbf{Qualitative results of point map estimation.}
  We visualize the estimated point maps of each method on RealX3D~\cite{liu2026realx3d}, NeRF On-the-go~\cite{ren2024nerf_onthego}, and RobustNeRF~\cite{sabour2023robustnerf}.}
    \label{fig:qual_ptcld}\vspace{-10pt}
\end{figure*}

\paragrapht{Overall objective.}
The final objective is $\mathcal{L} = \mathcal{L}_{\text{flow}} + \lambda_{\text{attn}} \mathcal{L}_{\text{attn}} + \lambda_{\text{SupCon}} \mathcal{L}_{\text{SupCon}},$
where $\lambda_{\text{attn}}$ and $\lambda_{\text{SupCon}}$ are balancing weights, and $\mathcal{L}_{\text{attn}}$ is
the attention alignment loss used in prior work to improve view consistency~\cite{kwon2025cameo, kim2026geometry}, detailed in the supplementary material (\suppref{sec:supp_impl}{Sec.~C}).
Distractor masks and clean geometry are used only for supervision, not at inference.

\subsection{Token-wise adaptive inference}
\label{sec:method_inference}
In diffusion-based generation, not all tokens require the same amount of refinement, as some regions stabilize within a few steps while others require further updates~\cite{liu2026region_ras, chen2025regione, chu2026not}.
Similarly, static tokens, \ie, source tokens not occluded by distractors, remain close to their clean counterparts despite perturbations through DA3's global attention, whereas distractor tokens and novel-view tokens require substantial updates.
We therefore assign different numbers of integration steps to individual tokens according to their refinement needs, without requiring distractor masks at inference.

\paragrapht{Remaining-motion-based stopping.}
Let $j = 0, \dots, J-1$ index the Euler updates on a grid $0 = t_0 < \cdots < t_J = 1$, and let $\mathbf{z}^{(j)} = \mathbf{z}(t_j)$ and $\mathbf{v}^{(j)}$ denote the flow state and predicted velocity of a source patch token at $t_j$.
After each update $\mathbf{z}^{(j+1)} = \mathbf{z}^{(j)} + \Delta t_j\,\mathbf{v}^{(j)}$ with $\Delta t_j = t_{j+1} - t_j$, we estimate how far the token would still move until $t = 1$ relative to its current magnitude,
\begin{equation}
  r^{(j)} = \frac{(1 - t_{j+1}) \|\mathbf{v}^{(j)}\|}{\|\mathbf{z}^{(j+1)}\|}.
\end{equation}
After a short warm-up, a token stops as soon as $r^{(j)} < \eta$, while target-view tokens remain active throughout.
Unlike the per-step change, the remaining motion accounts for the entire rest of the trajectory, so tokens that move slowly but still require substantial correction do not stop prematurely.
We calibrate $\eta$ on the training set so that fewer than 1\% of distractor tokens stop early, and the same threshold transfers to unseen test scenes without re-tuning (\suppref{sec:supp_impl}{Sec.~C}).

\paragrapht{Endpoint extrapolation and cached attention.}
Rather than freezing a terminated token at its current state, we extrapolate it to the clean endpoint with its last predicted velocity, as in one-step estimation for converged regions~\cite{chen2025regione},
\begin{equation}
  \hat{\mathbf{z}}^{\text{clean}} = \mathbf{z}^{(j+1)} + (1 - t_{j+1})\,\mathbf{v}^{(j)},
\end{equation}
and exclude it from subsequent computation.
Following~\cite{liu2026region_ras, chu2026not}, its keys and values from the last active pass are cached and remain accessible to the active tokens, preserving the context needed to complete distractor regions.
As a result, computation is concentrated on the tokens that still require refinement, substantially reducing inference cost while further improving reconstruction quality, as the extrapolated endpoints of converged tokens avoid the errors that further integration would accumulate (\cref{sec:exp_ablation}).

% Table 2
\begin{table*}[t!]
\centering
\caption{
\textbf{Point map estimation on RealX3D~\cite{liu2026realx3d}}
under 20/40/60\% distractor ratios, using three groups per scene at each ratio.
Acc, Comp, and Overall are in cm.
\legendbox{bestcell}{Best} and \legendbox{secondcell}{second-best} results are shaded.
}\vspace{-10pt}
\label{tab:realx3d_pointmap}
\resizebox{\textwidth}{!}{%
\begin{tabular}{l|cccc|cccc|cccc|cccc}
\toprule
\multirow{2}{*}{Method}
& \multicolumn{4}{c|}{20\%}
& \multicolumn{4}{c|}{40\%}
& \multicolumn{4}{c|}{60\%}
& \multicolumn{4}{c}{Avg.} \\
\cmidrule(lr){2-5} \cmidrule(lr){6-9}
\cmidrule(lr){10-13} \cmidrule(lr){14-17}
& Acc$\downarrow$ & Comp$\downarrow$ & Overall$\downarrow$ & NC$\uparrow$
& Acc$\downarrow$ & Comp$\downarrow$ & Overall$\downarrow$ & NC$\uparrow$
& Acc$\downarrow$ & Comp$\downarrow$ & Overall$\downarrow$ & NC$\uparrow$
& Acc$\downarrow$ & Comp$\downarrow$ & Overall$\downarrow$ & NC$\uparrow$ \\
\midrule
Fast3R~\cite{yang2025fast3r}
& 14.63 & 9.14 & 11.88 & 0.683
& 14.15 & 7.93 & 11.04 & 0.667
& 16.43 & 8.09 & 12.26 & 0.661
& 15.07 & 8.39 & 11.73 & 0.670 \\
VGGT~\cite{wang2025vggt}
& 5.31 & 3.46 & 4.39 & 0.829
& 7.28 & 3.70 & 5.49 & 0.812
& 8.76 & 3.79 & 6.27 & 0.804
& 7.11 & 3.65 & 5.38 & 0.815 \\
$\pi^3$~\cite{wang2026pi}
& 7.17 & 4.61 & 5.89 & 0.804
& 8.75 & 4.36 & 6.56 & 0.791
& 10.43 & 4.66 & 7.54 & 0.777
& 8.78 & 4.54 & 6.66 & 0.791 \\
DA3~\cite{lin2025depth}
& 4.41 & \second{2.46} & \second{3.44} & \second{0.863}
& 6.21 & \best{2.42} & \second{4.31} & \second{0.853}
& 7.51 & \best{2.29} & \second{4.90} & \second{0.852}
& 6.04 & \best{2.39} & \second{4.22} & \second{0.856} \\
VGTW~\cite{pan2026visual_vgtw}
& \second{3.88} & 11.38 & 7.63 & 0.854
& \second{4.19} & 11.30 & 7.75 & 0.843
& \second{4.40} & 9.43 & 6.91 & 0.842
& \second{4.16} & 10.70 & 7.43 & 0.846 \\
\midrule
\textbf{Ours}
& \best{3.06} & \best{2.39} & \best{2.73} & \best{0.865}
& \best{3.68} & \second{2.63} & \best{3.15} & \best{0.858}
& \best{3.82} & \second{2.32} & \best{3.07} & \best{0.861}
& \best{3.52} & \second{2.45} & \best{2.98} & \best{0.861} \\
\bottomrule
\end{tabular}%
}\vspace{-10pt}
\end{table*}

\section{\ourdataset Dataset Construction}
\label{sec:dataset}

We construct \textbf{\ourdataset}, a synthetic paired dataset for training \ourmodel, by inserting 3D objects into photorealistic indoor scenes from Hypersim~\cite{roberts2021hypersim}.
\ourdataset spans 353 scenes organized into approximately 20K four-view groups (80K clean-distractor image pairs across 141.1K unique images) at a resolution of $1024\!\times\!768$, with additional details in \suppref{sec:supp_dataset}{Sec.~A} of the supplementary material.
Each multi-view sample provides, for every view, a distractor-corrupted image, its pixel-aligned clean counterpart, a distractor mask, a camera pose, a depth map, and a point map.
As summarized in \cref{tab:data_stat_full}, existing real-world benchmarks either lack paired clean ground truth or cover only a handful of scenes without distractor masks, whereas \ourdataset is the first to combine paired supervision, per-pixel distractor masks, and full geometry at scale, while also including explicit static objects that must be preserved.
Moreover, since the pipeline is fully synthetic, the number, identity, and placement of distractors can be freely controlled, allowing the dataset to scale to arbitrary numbers of paired samples without additional capture.
\Cref{fig:dataset_pipeline} illustrates the construction pipeline.

Each inserted object is either a \emph{transient distractor}, which changes its placement or identity across views and must be removed, or a \emph{static object}, which stays fixed in world coordinates and must be preserved.
In a \emph{transient-only sample}, the clean image is the original scene and its corrupted counterpart adds transient distractors.
In a \emph{static-augmented sample}, we additionally insert a static object consistently across views, so that it appears in both images of each pair, while transient distractors appear only in the corrupted image.
With transient-only samples alone, every inserted object is a distractor, so the model could simply learn to erase anything that looks synthetic.
Static-augmented samples remove this shortcut because both roles share the same asset pool and placement rules, so appearance alone cannot tell them apart and the model must rely on cross-view consistency.

% Table 3
\begin{table}[t]
\centering
\caption{
\textbf{Depth estimation on RealX3D~\cite{liu2026realx3d}}
across distractor ratios.
\legendbox{bestcell}{Best} and \legendbox{secondcell}{second-best} results are shaded.
}\vspace{-10pt}
\label{tab:realx3d_depth}
\resizebox{\linewidth}{!}{%
\begin{tabular}{l|cc|cc|cc|cc}
\toprule
\multirow{2}{*}{Method}
& \multicolumn{2}{c|}{20\%}
& \multicolumn{2}{c|}{40\%}
& \multicolumn{2}{c|}{60\%}
& \multicolumn{2}{c}{Avg.} \\
\cmidrule(lr){2-3} \cmidrule(lr){4-5}
\cmidrule(lr){6-7} \cmidrule(lr){8-9}
& AbsRel$\downarrow$ & $\delta_1\uparrow$
& AbsRel$\downarrow$ & $\delta_1\uparrow$
& AbsRel$\downarrow$ & $\delta_1\uparrow$
& AbsRel$\downarrow$ & $\delta_1\uparrow$ \\
\midrule
Fast3R~\cite{yang2025fast3r}
& 0.057 & 95.7
& 0.061 & \second{93.9}
& 0.072 & \second{92.4}
& 0.063 & \second{94.0} \\
VGGT~\cite{wang2025vggt}
& 0.036 & \second{96.2}
& \second{0.050} & 93.8
& \second{0.063} & 91.5
& 0.050 & 93.8 \\
$\pi^3$~\cite{wang2026pi}
& 0.042 & 95.9
& 0.056 & 93.4
& 0.072 & 91.1
& 0.057 & 93.5 \\
DA3~\cite{lin2025depth}
& \second{0.035} & 96.0
& \second{0.050} & 93.6
& \second{0.063} & 91.2
& \second{0.049} & 93.6 \\
VGTW~\cite{pan2026visual_vgtw}
& 0.276 & 73.0
& 0.251 & 75.6
& 0.222 & 78.5
& 0.249 & 75.7 \\
\midrule
\textbf{Ours}
& \best{0.023} & \best{98.1}
& \best{0.028} & \best{97.5}
& \best{0.028} & \best{97.2}
& \best{0.026} & \best{97.6} \\
\bottomrule
\end{tabular}%
}\vspace{-10pt}
\end{table}

\section{Experiments}
\label{sec:exp}

\subsection{Experimental setup}
\label{sec:exp_setup}

\paragrapht{Datasets and baselines.}
\ourmodel is trained only on \ourdataset (\cref{sec:dataset}) and evaluated without any fine-tuning on three real-world benchmarks: RealX3D~\cite{liu2026realx3d}, which provides laser-scanned point clouds, metric depth, and camera poses, and NeRF On-the-go~\cite{ren2024nerf_onthego} and RobustNeRF~\cite{sabour2023robustnerf}, which we use for camera pose estimation with their provided poses as ground truth.
We compare with feed-forward reconstruction models, Fast3R~\cite{yang2025fast3r}, VGGT~\cite{wang2025vggt}, $\pi^3$~\cite{wang2026pi}, and DA3~\cite{lin2025depth}, and with the distractor-aware feed-forward model VGTW~\cite{pan2026visual_vgtw}.

% Table 4
\begin{table}[t]
\centering
\caption{
\textbf{Camera pose estimation on RealX3D~\cite{liu2026realx3d}, On-the-go~\cite{ren2024nerf_onthego}, and RobustNeRF~\cite{sabour2023robustnerf}}, averaged over 20/40/60\% distractor ratios (per-ratio results in \suppref{sec:supp_results}{Sec.~D}).
\legendbox{bestcell}{Best} and \legendbox{secondcell}{second-best} results per dataset are shaded.
}\vspace{-10pt}
\label{tab:pose_avg}
\setlength{\tabcolsep}{3pt}
\resizebox{\linewidth}{!}{%
\begin{tabular}{l|ccc|ccc|ccc}
\toprule
\multirow{2}{*}{Method}
& \multicolumn{3}{c|}{RealX3D~\cite{liu2026realx3d}}
& \multicolumn{3}{c|}{On-the-go~\cite{ren2024nerf_onthego}}
& \multicolumn{3}{c}{RobustNeRF~\cite{sabour2023robustnerf}} \\
\cmidrule(lr){2-4} \cmidrule(lr){5-7} \cmidrule(lr){8-10}
& ATE$\downarrow$ & RPE$_{\mathrm{t}}\downarrow$ & RPE$_{\mathrm{r}}\downarrow$
& ATE$\downarrow$ & RPE$_{\mathrm{t}}\downarrow$ & RPE$_{\mathrm{r}}\downarrow$
& ATE$\downarrow$ & RPE$_{\mathrm{t}}\downarrow$ & RPE$_{\mathrm{r}}\downarrow$ \\
\midrule
Fast3R~\cite{yang2025fast3r}
& 2.18 & 3.39 & 0.540
& 10.1 & 17.3 & 4.97
& 9.12 & 18.8 & 3.71 \\
VGGT~\cite{wang2025vggt}
& 0.848 & 1.30 & 0.189
& 1.60 & 2.88 & 0.473
& 0.950 & 1.76 & 0.462 \\
$\pi^3$~\cite{wang2026pi}
& 0.857 & 1.37 & 0.195
& 1.64 & 2.81 & 0.417
& 0.921 & 1.72 & \second{0.329} \\
DA3~\cite{lin2025depth}
& \second{0.499} & \best{0.852} & \second{0.149}
& \second{0.994} & \second{1.78} & \second{0.304}
& \second{0.852} & \second{1.65} & 0.432 \\
VGTW~\cite{pan2026visual_vgtw}
& 1.01 & 1.51 & 0.232
& 1.76 & 3.26 & 0.598
& 1.33 & 2.47 & 0.756 \\
\midrule
\textbf{Ours}
& \best{0.482} & \second{0.863} & \best{0.140}
& \best{0.921} & \best{1.62} & \best{0.301}
& \best{0.713} & \best{1.29} & \best{0.317} \\
\bottomrule
\end{tabular}%
}\vspace{-10pt}
\end{table}

\paragrapht{Evaluation protocol.}
We introduce a reproducible protocol with three settings that differ only in the degree of distractor contamination.
For each trial, we sample $N = 10$ source views from the same scene, of which $\{2, 4, 6\}$ contain distractors, and the rest are clean, yielding distractor ratios of 20\%, 40\%, and 60\%.
The sampling is repeated with three different seeds, and we report the mean over trials.
All methods are evaluated on identical sampled sets.

\paragrapht{Implementation details.}
We use the frozen DA3-Giant~\cite{lin2025depth}, whose encoder has $L = 40$ layers with $C = 1536$ channels, and complete the features at layer $K = 18$, preceding the decoder layers $\{20, 28, 34, 40\}$.
The completion network has an eight-block encoder and a six-block decoder, with $\sigma = 0.3$, $\lambda_{\text{attn}} = 1.0$, and $\lambda_{\text{SupCon}} = 0.05$.
We train on \ourdataset with $V = 4$ views per sample, using $N \in \{2, 3\}$ source views and $M = V - N$ target views. At inference, we jointly complete ten source views and one target view with at most 50 Euler updates, terminating source patch tokens after the first five updates once $r^{(j)} < 0.155$, and reconstruct from the completed source features only.
Further details are in \suppref{sec:supp_impl}{Sec.~C} of the supplementary material.

\subsection{Experimental results}
\label{sec:exp_main}

\paragrapht{Point map estimation.} 
\begin{figure*}[t]
  \centering
  \includegraphics[width=\linewidth]{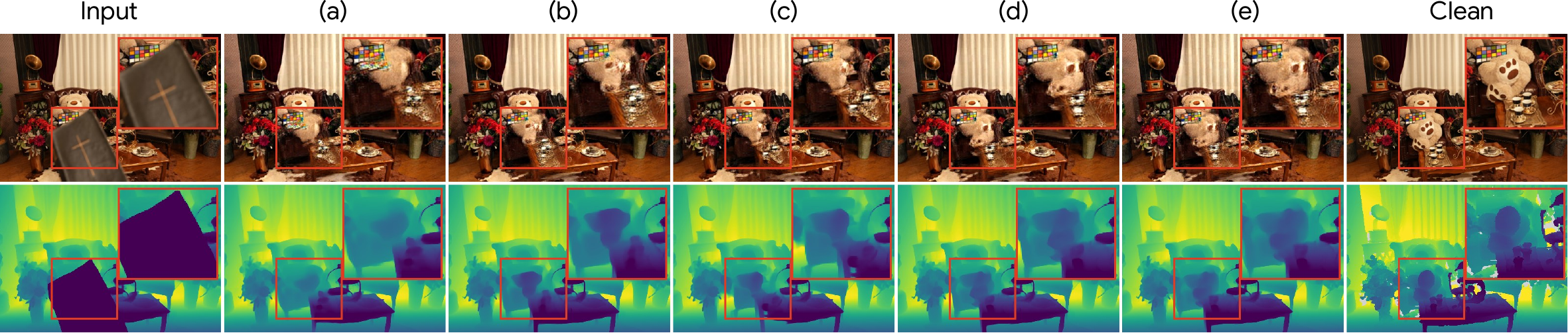}\vspace{-5pt}
  \caption{\textbf{Qualitative ablation.} Decoded RGB (top) and depth (bottom) of a distractor view for each variant (a)--(e) in \cref{tab:realx3d_ablation}.}
    \label{fig:ablation}\vspace{-10pt}
\end{figure*}
\Cref{tab:realx3d_pointmap} reports accuracy (Acc) and completeness (Comp) \cite{seitz2006comparison}, the mean distances from predicted to ground-truth points and vice versa, their mean as the Chamfer distance (Overall) \cite{aanaes2016large}, and normal consistency (NC) \cite{mescheder2019occupancy}, after Sim(3) alignment to the ground truth.
Without filtering, feed-forward baselines reconstruct the distractors as part of the scene (\cref{fig:qual_ptcld}; more in \suppref{sec:supp_qual}{Sec.~E}), and the accuracy of VGGT, $\pi^3$, and DA3 deteriorates as the distractor ratio grows, from 4.41 to 7.51\,cm for DA3.
VGTW preserves accuracy by filtering distractor regions but leaves holes where the occluded scene should be, resulting in a completeness error more than four times ours.
By completing the corrupted features, \ourmodel achieves the best accuracy, Overall, and NC under every distractor ratio, with completeness on par with the unfiltered DA3.

\paragrapht{Depth estimation.}
We report AbsRel, the mean absolute relative error, and $\delta_1$ \cite{eigen2014depth}, the fraction of pixels whose ratio to the ground truth is within $1.25$ (\cref{tab:realx3d_depth}).
\ourmodel achieves the best results under all distractor ratios, and its advantage widens with contamination: the AbsRel of the strongest baselines rises from about 0.036 at 20\% to 0.063 at 60\%, whereas ours stays between 0.023 and 0.028.
This is consistent with the completed features encoding the depth of the static surfaces behind the distractors rather than that of the distractors themselves.

\paragrapht{Camera pose estimation.}
In \cref{tab:pose_avg}, we report the absolute trajectory error (ATE) and relative pose error (RPE) \cite{sturm2012benchmark} after Sim(3) alignment \cite{umeyama1991least}.
\ourmodel achieves the lowest average ATE and rotation error on all three benchmarks, and the best overall results on On-the-go and RobustNeRF.
On RealX3D, where DA3 is already robust, \ourmodel performs on par with it in relative translation while improving ATE and rotation.

% Table 5
\begin{table}[t]
\centering
\caption{
\textbf{Ablation on training components and adaptive inference
on RealX3D~\cite{liu2026realx3d}.}
Averaged over 20/40/60\% distractor ratios.
Adaptive-off configurations use 50 Euler updates.
\legendbox{bestcell}{Best} and
\legendbox{secondcell}{second-best} results are shaded.
}\vspace{-10pt}
\label{tab:realx3d_ablation}
\resizebox{\linewidth}{!}{%
\begin{tabular}{
@{}c@{\hspace{3pt}}
@{\hspace{3pt}}c@{\hspace{5pt}}
c@{\hspace{5pt}}
c@{\hspace{3pt}}|
ccc|cc
}
\toprule
\multirow{2}{*}{}
& \multirow{2}{*}{SupCon}
& \multirow{2}{*}{NVS}
& \multirow{2}{*}{Adapt.}
& \multicolumn{3}{c|}{3D Point Map}
& \multicolumn{2}{c}{Depth} \\
\cmidrule(lr){5-7} \cmidrule(lr){8-9}
& & & &
Acc$\downarrow$ & Comp$\downarrow$ & Overall$\downarrow$
& AbsRel$\downarrow$ & $\delta_1\uparrow$ \\
\midrule
(a) & \xmark & \xmark & \xmark
& 4.08 & 2.80 & 3.44
& 0.030 & 97.2 \\
(b) & \cmark & \xmark & \xmark
& 4.05 & 2.84 & 3.44
& 0.030 & 97.3 \\
(c) & \xmark & \cmark & \xmark
& 3.88 & \second{2.74} & 3.31
& 0.028 & \second{97.5} \\
(d) & \cmark & \cmark & \xmark
& \second{3.78} & 2.77 & \multicolumn{1}{c|}{\second{3.28}}
& \second{0.027} & \best{97.6} \\
(e) & \cmark & \cmark & \cmark
& \best{3.52} & \best{2.45} & \multicolumn{1}{c|}{\best{2.98}}
& \best{0.026} & \best{97.6} \\
\bottomrule
\end{tabular}%
}\vspace{-10pt}
\end{table}

\subsection{Ablation studies and analysis}
\label{sec:exp_ablation}

\paragrapht{Component ablation.}
Rows (a)--(d) of \cref{tab:realx3d_ablation} ablate the supervised contrastive loss (SupCon) and the NVS branch on RealX3D under full 50-step integration.
Among the training components, the NVS branch yields the largest gain (c), improving both accuracy and depth, consistent with the stronger cross-view aggregation it encourages.
The contrastive loss alone has little effect (b), but combined with the NVS branch it further improves accuracy (d), giving the best results among these variants on all metrics except completeness, which varies by at most 0.1\,cm.
As shown in \cref{fig:ablation}, the contrastive loss recovers the texture of the static content behind distractors, while the NVS branch restores its geometric structure, yielding more accurate depth in occluded regions. 

\paragrapht{Effect of adaptive inference.}
\begin{figure}[t]
  \centering
  \includegraphics[width=\linewidth]{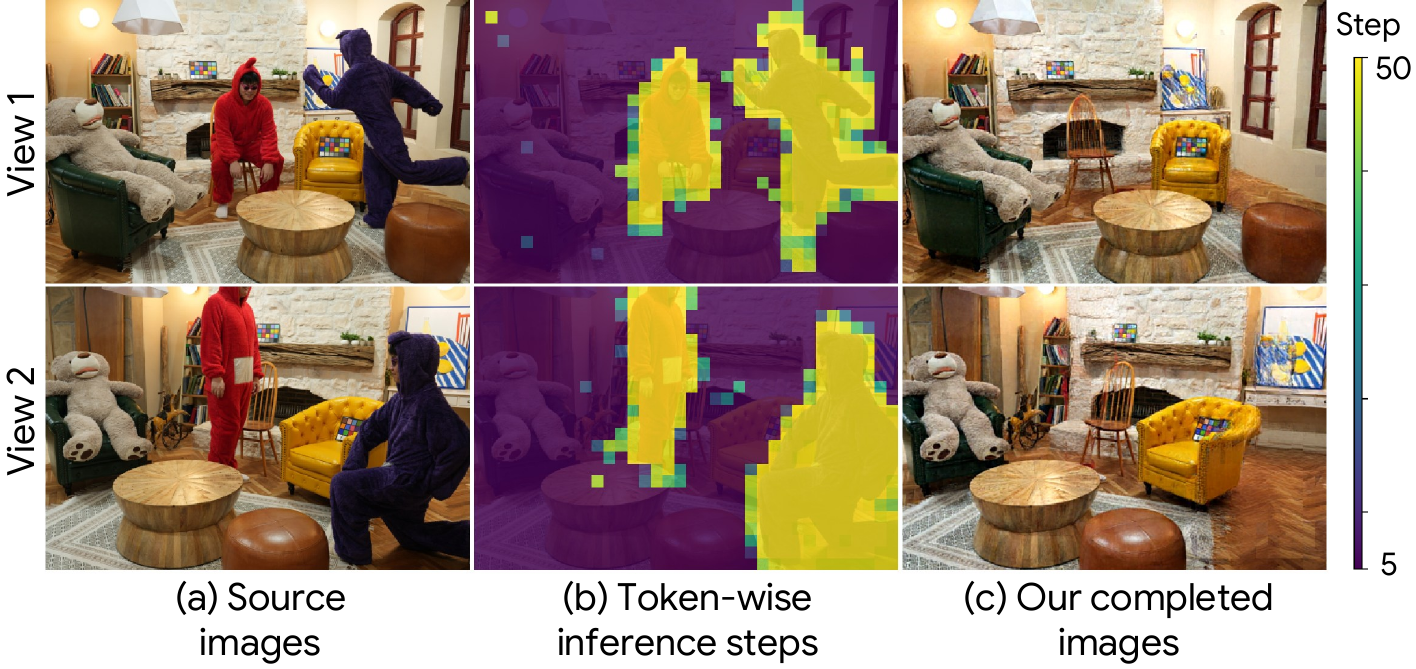}\vspace{-5pt}
  \caption{\textbf{Token-wise adaptive inference.} \ourmodel stops static tokens after the initial steps and keeps distractor tokens active until late steps, without distractor masks at inference.} 
    \label{fig:tokenwise_stopping_map}\vspace{-10pt}
\end{figure}

As shown in rows (d) and (e) of \cref{tab:realx3d_ablation}, token-wise adaptive inference reduces the Overall error from 3.28 to 2.98\,cm over full 50-step integration with the same checkpoint. We attribute this to reduced error accumulation: since the endpoint prediction of converged static tokens is already accurate, extrapolating to it avoids the errors that further Euler steps would accumulate.
\Cref{fig:tokenwise_stopping_map} confirms that static tokens terminate after the initial steps, whereas distractor tokens remain active until late steps, without any distractor mask.
Computational efficiency also benefits from restricting updates to active tokens, with the flow sampling time reduced from 85.87 to 21.66\,s (4.0$\times$) and the total runtime from 87.65 to 23.42\,s (3.7$\times$). Further details, including the runtime setup, are provided in \suppref{sec:supp_adaptive}{Sec.~D.4}.

\begin{figure*}[t]
  \centering
  \includegraphics[width=\linewidth]{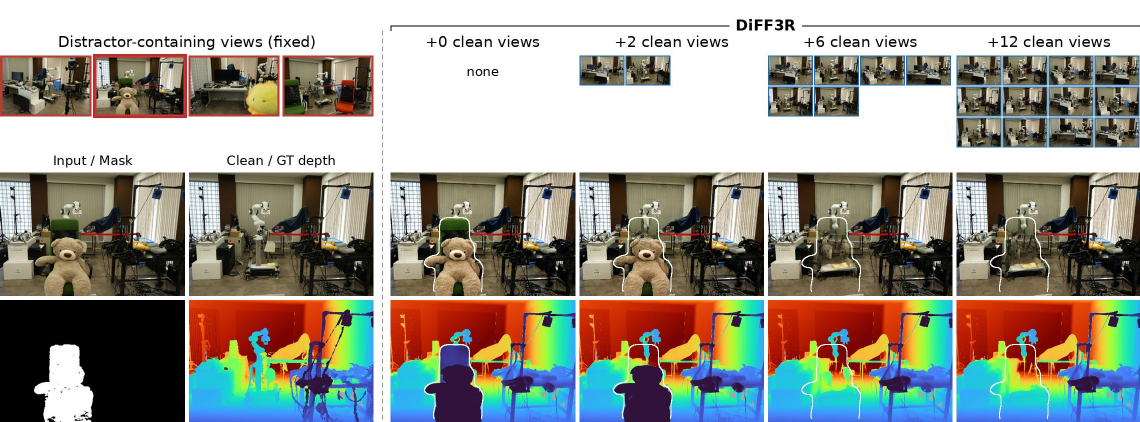}
  \caption{\textbf{Effect of the number of input clean views.}
Four distractor-containing views (top left) are fixed, and clean views are progressively added (top right).
For the highlighted distractor-containing view, DiFF3R completes the distractor region (white outline) in both RGB (middle) and depth (bottom) as more clean views are added.}
  \label{fig:supp_num_views}
\end{figure*}

% Table 6
\begin{table}[t]
\centering
\caption{\textbf{Effect of the number of input clean views on RealX3D~\cite{liu2026realx3d}.}
We compare completion within the distractor regions as clean views are added to four or eight distractor-containing (Dist.) source views.
$\delta_1$ is in \%, and PSNR is in dB.}
\label{tab:num_clean_views}
\small
\begin{tabular}{@{\hspace{3pt}}c@{\hspace{3pt}}c|cc|cc}
\toprule
\multirow{2}{*}{\# Dist.} & \multirow{2}{*}{\# Clean}
& \multicolumn{2}{c|}{Depth}
& \multicolumn{2}{c}{RGB} \\
\cmidrule(lr){3-4}\cmidrule(lr){5-6}
& & AbsRel$\downarrow$ & $\delta_1\uparrow$
& PSNR$\uparrow$ & LPIPS$\downarrow$ \\
\midrule
\multirow{4}{*}{4}
& 0  & 0.180 & 67.3 & 12.2 & 0.503 \\
& 2  & 0.141 & 77.7 & 13.3 & 0.436 \\
& 6  & 0.101 & 85.0 & 14.4 & 0.384 \\
& 12 & 0.081 & 88.5 & 14.9 & 0.363 \\
\midrule
\multirow{4}{*}{8}
& 0  & 0.162 & 72.2 & 13.2 & 0.449 \\
& 2  & 0.146 & 76.0 & 13.9 & 0.420 \\
& 6  & 0.115 & 82.0 & 14.8 & 0.380 \\
& 12 & 0.106 & 84.7 & 15.3 & 0.355 \\
\bottomrule
\end{tabular}
\end{table}

\paragrapht{Effect of the number of clean views.}
We evaluate how the number of clean views affects distractor completion. Given four or eight distractor-containing views from each of the eight dynamic scenes of RealX3D~\cite{liu2026realx3d}, we progressively add $k\in\{0,2,6,12\}$ clean source views from other viewpoints, with a fixed held-out target camera, and average over three random seeds.
As shown in \cref{tab:num_clean_views}, completion within the distractor regions improves consistently as more clean views are added: with four distractor views, AbsRel decreases from 0.180 to 0.081 and PSNR increases from 12.2 to 14.9\,dB, and the same trend holds with eight distractor views.
\Cref{fig:supp_num_views} illustrates this progression. Without clean views, \ourmodel retains the distractor, since the occluded static content is not observed in any input view. As clean views are added, the distractor regions are progressively completed, first the chair and subsequently the teddy bear seated on it, with the occluded static content recovered in both RGB and depth.
Notably, this is achieved without any distractor mask, as \ourmodel implicitly identifies distractors through cross-view consistency, so it naturally benefits from additional casual captures of the scene.

\begin{figure}[t]
  \centering
  \includegraphics[width=\linewidth]{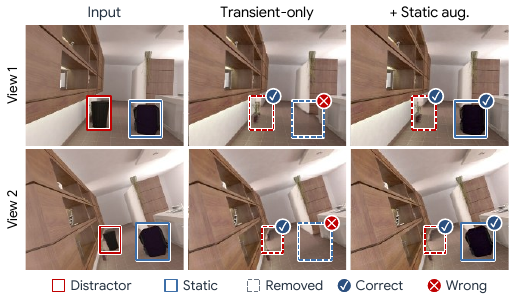}\vspace{-5pt}
  \caption{\textbf{Effect of static augmentation.} Transient-only training learns a shortcut on synthetic appearance, erasing both distractors (red) and static objects (blue). With static augmentation, the model removes only distractors while preserving static objects.}
    \label{fig:data_shortcut}
\end{figure}

\paragrapht{Effect of static-augmented samples in \ourdataset.}
\Cref{fig:data_shortcut} shows two views of a static-augmented sample containing two inserted objects with similar synthetic appearance.
The trash bin changes its position across views, appearing in front of the vase in one view and behind it in the other, and is thus a transient distractor to be removed, whereas the bag stays at the same 3D location and is a static object to be preserved.
When trained only on transient-only samples, the model learns to remove every inserted object regardless of its cross-view consistency, erasing the bag along with the trash bin (middle).
Adding the static-augmented samples resolves this shortcut, as the two roles share the same synthetic appearance and can only be distinguished by cross-view consistency; the model then removes only the trash bin while preserving the bag (right).
\section{Conclusion}
\label{sec:conclusion}

We presented \ourmodel, a feed-forward framework that reformulates distractor-free 3D reconstruction as cross-view feature completion in the representation space of a 3D foundation model.
Instead of filtering distractors out, \ourmodel restores the static content they occlude from other views, without distractor masks at inference.
A novel-view synthesis branch and a distractor-aware supervised contrastive loss further guide the network to retrieve only cross-view consistent content.
Trained only on the synthetic \ourdataset, \ourmodel achieves the best reconstruction quality on RealX3D and the lowest trajectory error on three real-world benchmarks.
More broadly, our results suggest that the representation space of 3D foundation models can serve as a space for restoring corrupted observations.
Regions occluded in all views remain open for future work.

\section*{LLM Usage Statement}
We used OpenAI's ChatGPT for feedback on manuscript writing and Anthropic's Claude for assistance with code generation, modification, and figure preparation.  All LLM-assisted outputs were reviewed and verified by the authors.

{
    %\clearpage
    \small
    \bibliographystyle{ieeenat_fullname}
    \bibliography{main}
}

\appendix

\clearpage
\onecolumn\twocolumn      
\renewcommand{\theHsection}{\Alph{section}}

\etocdepthtag.toc{supp}
\etocsettagdepth{mainpaper}{none}        
\etocsettagdepth{supp}{subsection}       
\etocsettocstyle{}{}                     

\makeatletter
\patchcmd{\l@section}{1.0em}{0.4em}{}{}  
\makeatother

\twocolumn[
{
    \begin{center}
        {\Large\bfseries \thetitle\par}
        {\large Supplementary Material\par}
    \end{center}
    
    \noindent\rule{\linewidth}{0.4pt}\par
    \tableofcontents
    \noindent\rule{\linewidth}{0.4pt}\par

    \begin{center}
        \includegraphics[width=\textwidth]{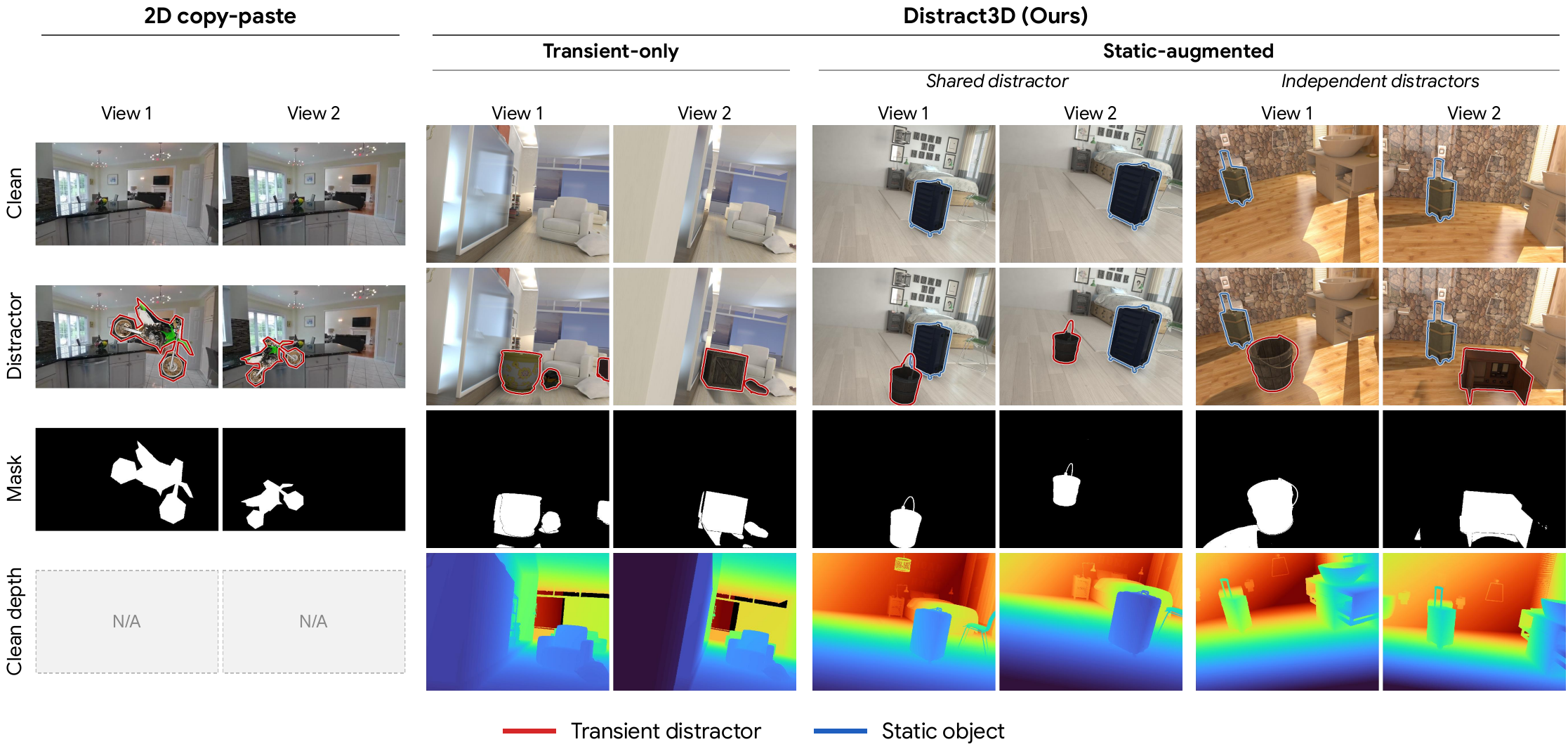}
        \captionof{figure}{\textbf{\ourdataset{} vs.\ 2D copy-paste.} Unlike 2D copy-paste~\cite{bao2024distractor_dggs}, \ourdataset{} renders 3D distractors with realistic shadows and occlusion, providing distractor masks and clean depth. Static-augmented adds persistent static objects (\textcolor{blue}{blue}) alongside transient distractors (\textcolor{red}{red}). This prevents the shortcut of treating every inserted object as a distractor, forcing the model to rely on cross-view consistency.}
        \label{fig:supp_teaser}
    \end{center}
}
]

\twocolumn[
{
  \begin{center}
    \includegraphics[width=\textwidth]{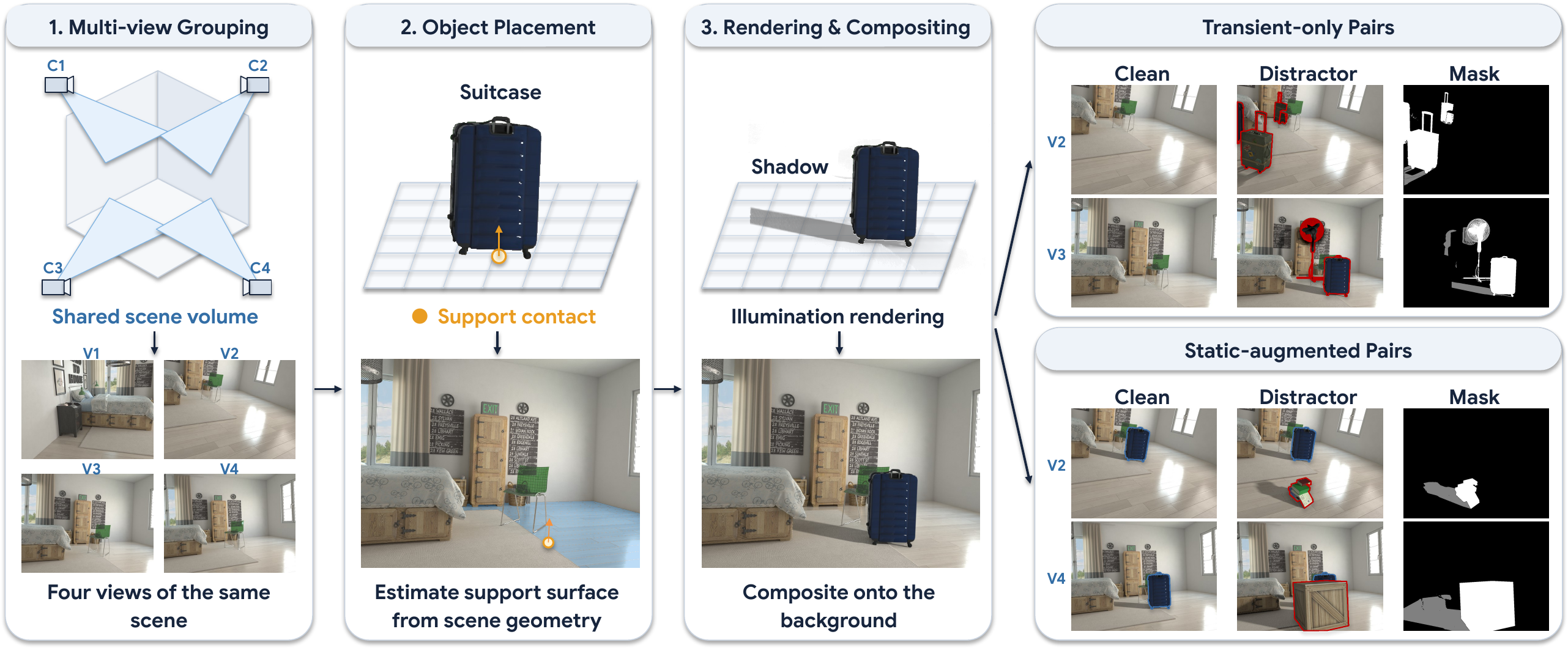}
    \captionof{figure}{\textbf{Distract3D data construction pipeline.} (1) Group multi-view images of the same scene, (2) place a distractor object on the estimated support surface, and (3) render it with shadows and composite it onto each view, yielding clean/distractor/mask pairs.}
    \label{fig:supp_data_auto_construction}
  \end{center}
  \vspace{0.5em}
}
]

\section{\ourdataset Dataset}
\label{sec:supp_dataset}
We provide additional details on the construction of \ourdataset (\cref{sec:dataset} of the main paper).
Unlike 2D cut-and-paste composition used in prior work~\cite{bao2024distractor_dggs}, \ourdataset renders inserted objects in 3D, producing realistic samples with physically consistent occlusions, shadows, and illumination (\cref{fig:supp_teaser}).
Beyond transient-only pairs, it also provides static-augmented pairs in which a persistent inserted object must be preserved alongside transient distractors, preventing the model from learning a shortcut that removes every object with synthetic appearance.
In total, \ourdataset spans 353 scenes organized into approximately 20K four-view groups (80K clean-distractor pairs), comprising 141.1K unique images.
Of these, 86.1K belong to transient-only samples and 55.0K to static-augmented samples, as the two static-augmented variants share roughly 18K clean targets.  
These samples are generated by a fully automatic pipeline with three stages: (1) multi-view grouping, (2) object placement, and (3) rendering and compositing (\cref{fig:supp_data_auto_construction}).
We will release the dataset and generation pipeline to support future research on distractor-free 3D reconstruction.

\paragrapht{(1) Multi-view grouping.}
We use RGB images, camera parameters, and world-space point maps from Hypersim~\cite{roberts2021hypersim}.
Each sample consists of overlapping views, so that content occluded by distractors in one view remains observable in others.
For transient-only samples, views are drawn from the same camera trajectory with at least $25\%$ covisibility with an anchor view; for static-augmented samples, we form fixed four-view groups and merge their point maps into a single scene surface, so that the static object is occluded and shadowed consistently across views.

\paragrapht{(2) Object placement.}
We use 100 objects from 30 categories of Objaverse-LVIS~\cite{deitke2023objaverse}, normalized to canonical orientations and category-dependent physical scales.
Objects are placed on floors or approximately horizontal support surfaces, aligned with the support normal and randomly rotated about it.
In transient-only samples (\cref{fig:supp_teaser}, Transient-only), one to three transient objects are placed independently in each view without assuming continuous motion, and the clean image is the original scene.
In a static-augmented group (\cref{fig:supp_teaser}, Static-augmented), we first place one static object fixed in world coordinates and then add one transient object per view.
In the \emph{shared-asset} variant (Shared distractor), the same transient asset changes only its placement across views; in the \emph{independent-assets} variant (Independent distractors), its identity also changes, with a distinct asset in each view.

\paragrapht{(3) Rendering and compositing.}
We estimate ambient and directional lighting from Hypersim diffuse illumination maps and render object and shadow passes in Blender Cycles, using the observed scene surfaces for occlusion and cast shadows.
The passes are composited with the original background in linear HDR space, and each pair shares the same exposure, tone mapping, and camera projection, yielding pixel-aligned supervision.
For static-augmented groups, illumination is fixed across views, the clean targets include the static object, and static and transient objects are rendered jointly to account for their mutual occlusions.
The ground-truth distractor mask is formed as the union of the visible transient-object silhouette and its cast shadow, excluding the inserted static object in static-augmented groups.

% ----------------------------------------------------------------------------
\section{Motivation and Design Rationale}
\label{sec:supp_motivation}

\subsection{Linear Probing Details}
\label{sec:supp_linear_probe}

\begin{figure}[t]
  \centering
  \includegraphics[width=\linewidth]{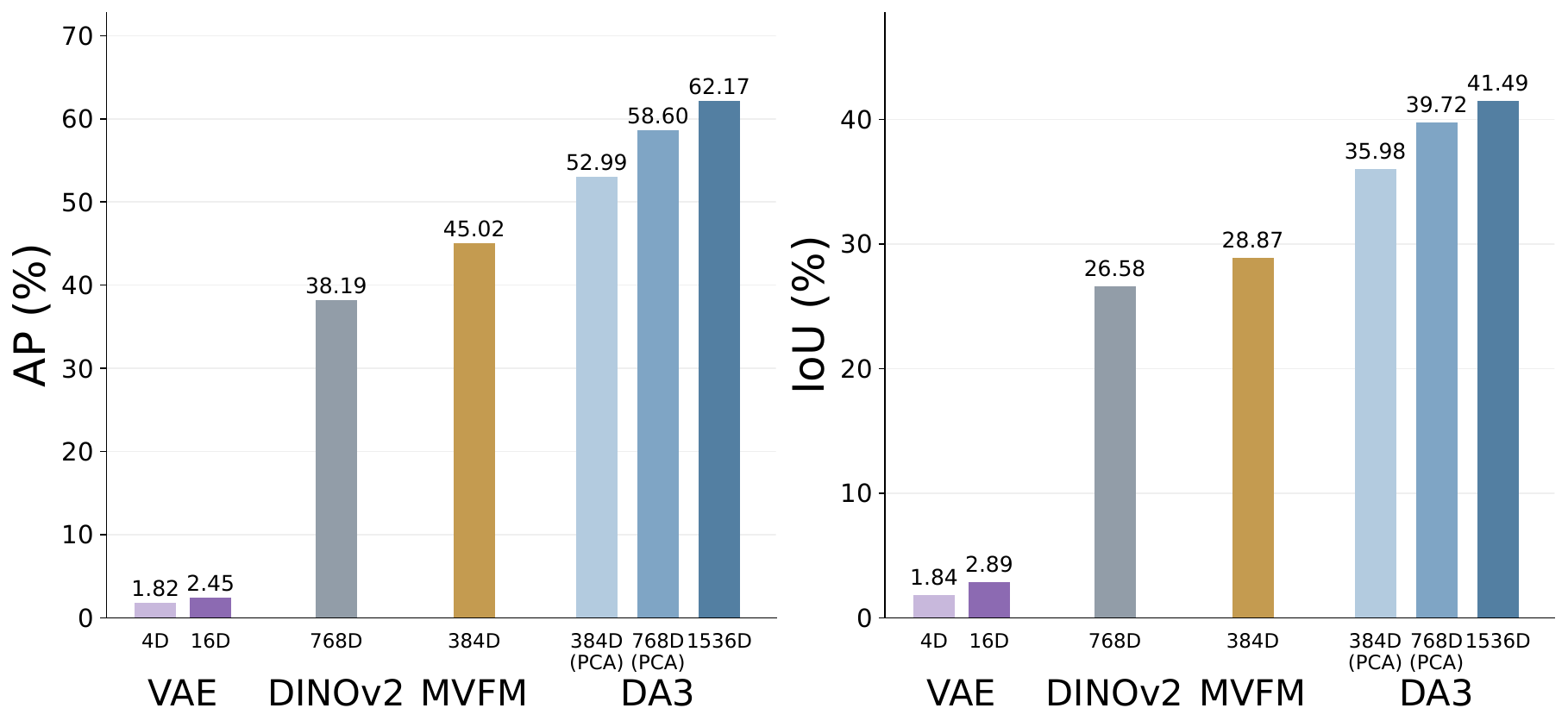}
  \caption{\textbf{Linear probing of distractors across frozen feature spaces.}
Mean AP (left) and IoU (right) averaged over four layer-wise probes (single latent for VAE), with feature dimensions shown below each bar.
DA3 outperforms all other encoders even after PCA reduction to match the dimensions of DINOv2 (768D) and MVFM (384D).}
    \label{fig:supp_motivation}
\end{figure}

\paragrapht{Probe setup.}
We provide detailed results in \cref{fig:supp_motivation} for the linear probing experiment in \cref{fig:motivation_probing} of the main paper, which measures how linearly accessible distractor information is in each frozen feature space.
We construct the probing data from the static-augmented groups of \ourdataset (two variants per scene) and partition them into scene-disjoint training, validation, and test sets containing 204, 26, and 26 four-view groups from 102, 13, and 13 scenes, respectively.
Because each view contains both a persistent static object and a transient distractor rendered from the same asset pool, the probe cannot rely on synthetic appearance alone and must distinguish distractors through cross-view consistency.
Each patch token is labeled as a distractor if its distractor mask covers more than 50\% of the patch.
We evaluate the VAEs of Stable Diffusion 2.1 and 3.5 Medium (4- and 16-dimensional), DINOv2 ViT-B/14 (768-dimensional), MVFM ViT-S/14 without Pl\"ucker conditioning (384-dimensional), and DA3-Giant (1536-dimensional).
For each transformer encoder, we independently probe four layers---layers 3, 6, 9, and 12 for DINOv2 and MVFM, and layers 14, 18, 22, and 26 for DA3---and average their test metrics.
For each VAE, we probe its single posterior-mean latent representation.
On each layer, we apply parameter-free LayerNorm and train an independent per-token logistic-regression probe that cannot aggregate spatial or cross-view context on its own.
The probe is optimized with class-balanced binary cross-entropy and $\ell_2$ regularization selected by validation average precision (AP), and evaluated on the test set by AP and by intersection-over-union (IoU), for which the probability threshold of each probe is selected to maximize validation IoU.
To control for feature dimension, we additionally reduce each DA3 layer to 384 dimensions and 768 dimensions using PCA fitted exclusively on training features, matching MVFM and DINOv2, respectively.

\paragrapht{Results.}
As shown in \cref{fig:supp_motivation}, DA3 achieves the highest mean AP (62.2\%) and IoU (41.5\%), outperforming MVFM (45.0\% / 28.9\%), DINOv2 (38.2\% / 26.6\%), and the VAEs (at most 2.5\% / 2.9\%).
After PCA reduction to 768 and 384 dimensions, matching DINOv2 and MVFM, respectively, DA3 still achieves 58.6\% and 53.0\% mean AP, outperforming the dimension-matched encoders and indicating that its advantage is not merely due to higher feature dimensionality.
Although a per-token linear probe is not intended as a standalone detector, this large margin over DINOv2, MVFM, and VAEs on static-augmented scenes shows that DA3 encodes a much stronger cross-view geometric inconsistency signal for our completion network.

\begin{figure*}[t]
  \centering
  \includegraphics[width=\textwidth]{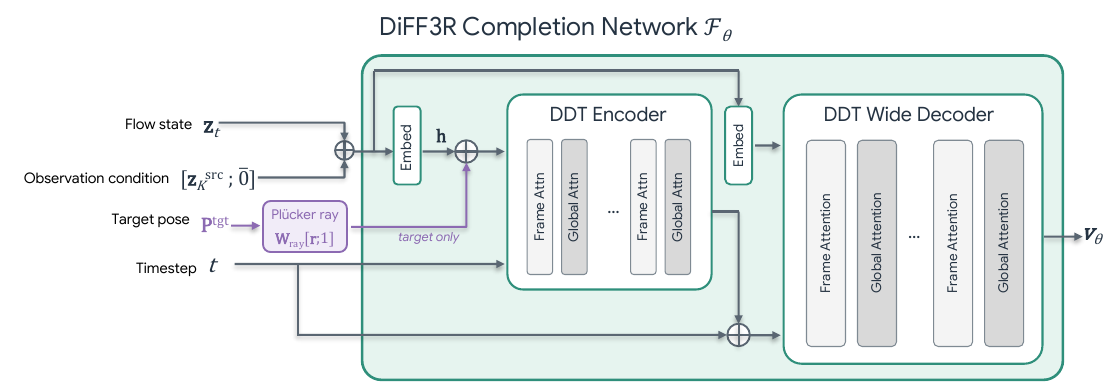}
  \caption{\textbf{Architecture of the \ourmodel completion network.}
}
\label{fig:supp_architecture}
\end{figure*}

\subsection{Comparison with GARD}
\label{sec:supp_gard}
\ourmodel builds upon the representation-space restoration framework of GARD~\cite{kim2026geometry}, adopting its frozen DA3-Giant backbone (layer-18 feature space), interpolated flow-matching formulation, base DiT$^{\text{DH}}$ architecture, and pretrained RGB decoder.
To support joint novel-view feature synthesis, we extend the network with target-view placeholders conditioned on Pl\"ucker rays following~\cite{jang2026repurposing_gld}.
Initializing from the pretrained GARD checkpoint provides a strong prior for transporting perturbed features back onto the decodable DA3 feature manifold, allowing training to focus on the challenges specific to transient distractors rather than learning DA3-space feature restoration from scratch.

Despite this shared foundation, distractor-free 3D reconstruction poses distinct geometric requirements compared to the image degradation restoration setting addressed by GARD.
In degradation restoration, corruption carries low-level visual cues and the underlying scene remains partially observable at the same pixels.
By contrast, a transient distractor is a sharp, geometrically valid 3D surface that is indistinguishable from a static object from a single view and completely occludes the static surface behind it.
Handling such observations requires both distinguishing transient from persistent objects via cross-view consistency and retrieving completely hidden surfaces from other views rather than denoising locally.
These requirements directly motivate our role-aware \textbf{\ourdataset} dataset---which pairs transient distractors with persistent static objects drawn from the same asset pool---as well as our \textbf{NVS branch}, our \textbf{distractor-aware SupCon loss}, and a \textbf{distractor-aware adaptation of the attention-alignment loss}~\cite{kim2026geometry, kwon2025cameo} that excludes distractor patches as keys for all queries and, for distractor queries, restricts attention to static tokens in other views.

Furthermore, unlike global image degradations that affect a frame uniformly, distractors corrupt only localized regions in a subset of views, leaving most scene tokens already clean.
\textbf{Token-wise adaptive inference} exploits this spatial sparsity by stopping converged static tokens early, concentrating computation on distractor regions ($3.7\times$ lower runtime) while also improving geometry over full 50-step integration (\cref{sec:supp_adaptive}).

\Cref{tab:supp_gard} separates the effect of adapting GARD to \ourdataset from the additional gains of \ourmodel's modeling and inference components.
Evaluated out of the box, the pretrained GARD checkpoint performs worse than unmodified DA3 (5.43 vs.\ 4.22\,cm Overall error), showing that it does not handle transient distractors.
Training the GARD architecture on \ourdataset (DiFF3R$_{\text{base}}$) reduces Overall error to 3.44\,cm (AbsRel 0.030).
Incorporating \ourmodel's NVS branch, distractor-aware SupCon, and token-wise adaptive inference further lowers Overall error to 2.98\,cm and depth AbsRel to 0.026 at $3.7\times$ lower runtime (with individual component contributions detailed in \cref{tab:realx3d_ablation} of the main paper).
Thus, \ourdataset provides the paired supervision needed to adapt representation-space restoration to transient distractors, while \ourmodel's modeling and inference components deliver substantial further gains in both geometric accuracy and efficiency.

% Table 7
\begin{table}[t]
\centering
\caption{\textbf{Comparison with GARD on RealX3D~\cite{liu2026realx3d}.}
DiFF3R$_{\text{base}}$ uses the GARD architecture trained on \ourdataset, without the NVS branch, SupCon objective, and adaptive inference introduced in \ourmodel.
Results are averaged over 20/40/60\% distractor ratios.
Distances are in cm, and $\delta_1$ is in \%.
\legendbox{bestcell}{Best} and \legendbox{secondcell}{second-best} results are shaded.}
\label{tab:supp_gard}
\small
\setlength{\tabcolsep}{4pt}
\begin{tabular}{l|ccc|cc}
\toprule
\multirow{2}{*}{Method} & \multicolumn{3}{c|}{3D Point Map} & \multicolumn{2}{c}{Depth} \\
& Acc$\downarrow$ & Comp$\downarrow$ & Overall$\downarrow$ & AbsRel$\downarrow$ & $\delta_1\uparrow$ \\
\midrule
DA3~\cite{lin2025depth} & 6.04 & \best{2.39} & 4.22 & 0.049 & 93.6 \\
GARD~\cite{kim2026geometry} & 7.19 & 3.68 & 5.43 & 0.053 & 93.6 \\
DiFF3R$_{\text{base}}$ & \multicolumn{1}{|c}{\second{4.08}} & 2.80 & \multicolumn{1}{c|}{\second{3.44}} & \multicolumn{1}{|c}{\second{0.030}} & \second{97.2} \\
\midrule
\textbf{\ourmodel (Ours)} & \multicolumn{1}{|c}{\best{3.52}} & \second{2.45} & \multicolumn{1}{c|}{\best{2.98}} & \multicolumn{1}{|c}{\best{0.026}} & \best{97.6} \\
\bottomrule
\end{tabular}
\end{table}

% ----------------------------------------------------------------------------
\section{Implementation Details}
\label{sec:supp_impl}

\subsection{Training Details}
\label{sec:supp_training}

\paragrapht{Training dataset.}
We train on all scenes of \ourdataset except seven scenes held out for validation.
This partitions the 80K clean-distractor pairs (43K transient-only and 37K static-augmented) into 78K training pairs (346 scenes) and 2K validation pairs (7 scenes).
Each sample consists of $V=4$ views from a transient-only or static-augmented group, with $N$ sampled uniformly from $\{2,3\}$ and the remaining views used as targets.
Each source view uses its distractor-corrupted image with probability $0.7$ and otherwise its clean counterpart with an all-zero distractor mask, so the number of distractor-containing source views varies across samples.
Each epoch contains 10,000 transient-only groups and all static-augmented variants.
Images are resized to $378\times504$.
Distractor masks, defined as the union of the transient-object and shadow masks, are converted to patch-level labels by marking every $14\times14$ patch containing any distractor pixel.

\begin{figure*}[t!]
  \centering
  \includegraphics[width=\textwidth]{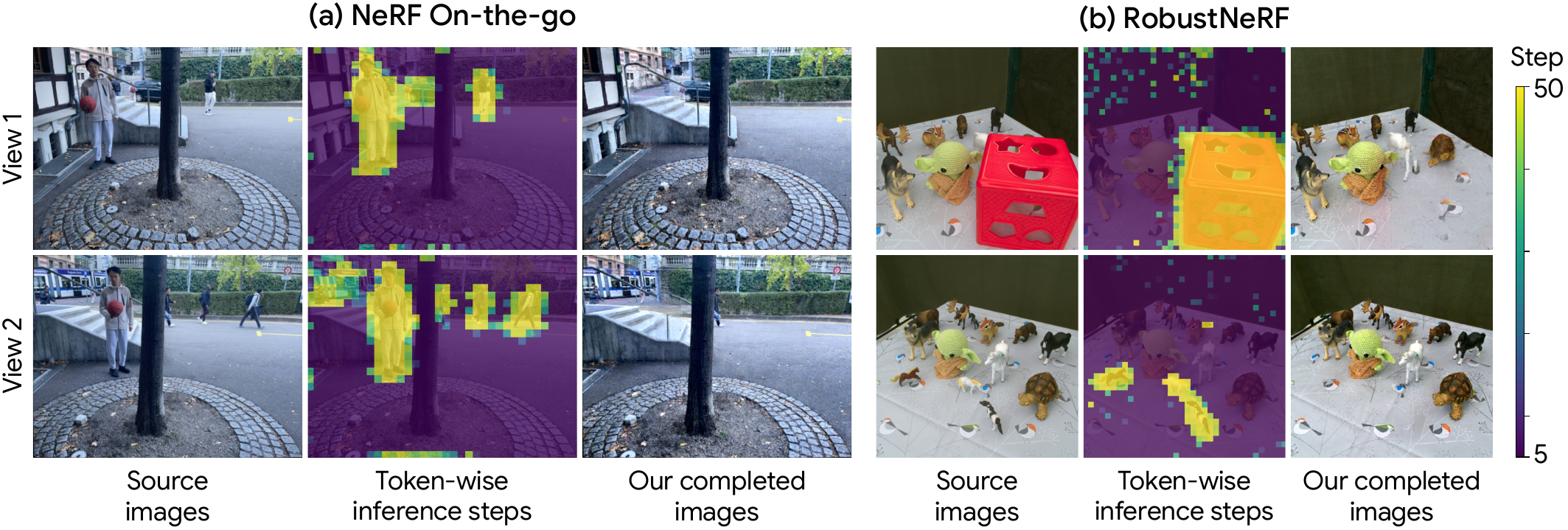}
  \caption{\textbf{Token-wise adaptive inference on unseen real-world benchmarks.}
  Using the fixed threshold $\eta=0.155$ calibrated on \ourdataset, \ourmodel terminates static tokens after the initial five updates while keeping distractor tokens active until late steps on both (a) NeRF On-the-go~\cite{ren2024nerf_onthego} and (b) RobustNeRF~\cite{sabour2023robustnerf}, completing occluded background regions without distractor masks.}
  \label{fig:supp_tokenwise_stopping_map_onthego}
\end{figure*}

\paragrapht{Training configuration.}
The eight-block encoder and six-block decoder of the completion network have widths of 1536 and 3072, respectively, each with 16 attention heads, and use QK normalization, RMSNorm, SwiGLU, and rotary positional embeddings, as visualized in \cref{fig:supp_architecture}.
The network is initialized from the pretrained checkpoint~\cite{kim2026geometry}, with the target-ray projection $\mathbf{W}_{\text{ray}}$ zero-initialized.
We train with AdamW ($\beta_1=0.9$, $\beta_2=0.95$) for 20 epochs with a global batch size of 16 on four NVIDIA H100 GPUs.
The learning rate is kept at $2\times10^{-4}$ for 15 epochs and then decays linearly, and we apply gradient clipping at 1.0 and evaluate with exponential moving average (EMA) weights (decay 0.9995).
For the supervised contrastive loss, we set $\tau_c=0.07$, sample up to 64 distractor negatives per anchor, and weight the loss by $1-t$.
Cross-view positives are the nearest 3D patches in the other source views that pass a cycle-consistency check and are not labeled as distractors, using point maps predicted by frozen DA3 from the clean images.

\paragrapht{Attention alignment loss.}
Following prior work~\cite{kwon2025cameo, kim2026geometry}, we align the global attention of $\mathbf{v}_\theta$ with geometric correspondences to strengthen cross-view reasoning. 
We make this alignment distractor-aware so that distractor-occluded tokens attend only to static content in other views.
We unproject the depth maps predicted by frozen DA3 on the clean images, average the 3D points within each patch, and define the target correspondence map as
\begin{equation}
  \mathbf{A}^{*} = \mathrm{softmax}\big(-\Delta / \tau + \mathbf{B}\big),
\end{equation}
where $\Delta$ contains the Euclidean distances between query and key patch points, $\tau=0.01$, and $\mathbf{B}$ is $0$ for valid keys and $-\infty$ otherwise.
Valid keys must lie close to the query in 3D and pass a cycle-consistency check, excluding distractor patches and (for distractor queries) patches in the same view.
The attention alignment loss $\mathcal{L}_{\text{attn}}$ is the cross-entropy between $\mathbf{A}^{*}$ and the head-averaged attention map of the first global-attention layer in the decoder, averaged separately over static and distractor queries and then summed.

\subsection{Inference Details}
\label{sec:supp_inference}
At inference, the $N=10$ source images are resized to a longer side of 504 pixels and jointly encoded by the frozen DA3-Giant encoder, from which we extract the layer-18 features.
Together with $M=1$ target view given only as Pl\"ucker rays, these features are completed by solving the flow ODE with a first-order Euler solver over 50 steps, where source patch tokens terminate early once their residual $r^{(j)}$ falls below a threshold $\eta$ after the first five steps.
The completed source features are then propagated through the remaining encoder layers, and the features at layers $\{20,28,34,40\}$ are fed to the geometry decoder and the RGB decoder~\cite{kim2026geometry} to obtain distractor-free geometry and images.
Point clouds are obtained by unprojecting the predicted depth with the predicted camera parameters, without confidence thresholding.
Throughout the paper, we refer to this procedure as feed-forward in the sense of inference-only prediction without per-scene optimization: adaptive inference takes 23.4\,s for ten views (\cref{tab:inference_efficiency}), compared with several minutes typically required by per-scene NeRF or 3DGS optimization.

\paragrapht{Target-view conditioning.}
All reported 3D reconstruction and pose results are computed from the source views only, and the target view affects them negligibly: source-view reconstruction changes by less than 0.06\,cm across target placements (inside, slightly outside, and far outside the source span; \cref{sec:supp_target_cond}).
Thus, \ourmodel requires no ground-truth poses at inference; the target view can be given an arbitrary pose relative to the first input view.
For reproducible evaluation of the NVS branch on RealX3D, we condition it on a held-out test camera pose, given only as Pl\"ucker rays without the target RGB image.
The first input view is fixed to the identity and serves only as the reference frame, so the only pose information provided to the model is the relative pose between the target camera and this view; no source-view pose is given.
This camera is used solely so that the novel-view outputs can be compared with the corresponding ground-truth image, and it lies within the span of the source cameras so that the target content is observed in at least one source view.

\begin{figure}[t]
  \centering
  \includegraphics[width=\linewidth]{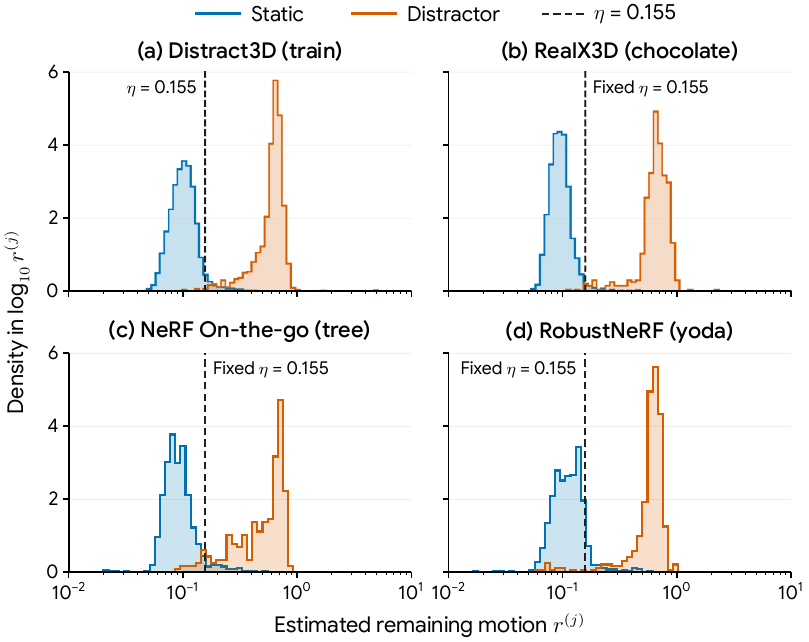}
  \caption{\textbf{Distribution of the estimated remaining motion after the first five updates.}
  The threshold $\eta=0.155$ is calibrated on (a) 20 groups from 10 \ourdataset training scenes so that fewer than $1\%$ of distractor tokens fall below it, and transfers without re-tuning to representative unseen test scenes from (b) RealX3D (\textit{chocolate})~\cite{liu2026realx3d}, (c) NeRF On-the-go (\textit{tree})~\cite{ren2024nerf_onthego}, and (d) RobustNeRF (\textit{yoda})~\cite{sabour2023robustnerf}.}
  \label{fig:tokenwise_threshold}
\end{figure}

\paragrapht{Generalization of the stopping threshold $\eta$.}
In \cref{fig:tokenwise_stopping_map} of the main paper, we visualize the number of integration steps assigned to each token on RealX3D, showing that static tokens terminate after the initial steps while distractor tokens remain active until late steps.
\Cref{fig:supp_tokenwise_stopping_map_onthego} extends this visualization to NeRF On-the-go and RobustNeRF with the same $\eta=0.155$ calibrated on \ourdataset, where the active tokens closely coincide with the distractor regions, even in outdoor scenes that differ substantially from the indoor training data.
\Cref{fig:tokenwise_threshold} further shows the distribution of the remaining motion $r^{(j)}$ after the first five updates.
Static and distractor tokens are clearly separated on the \ourdataset training scenes used for calibration (a) and remain so around $\eta$ on unseen test scenes without re-tuning (b--d).
Thus, the remaining motion serves as an implicit distractor indicator, concentrating computation where completion is needed without distractor masks.

% Table 8
\begin{table*}[t]
\centering
\caption{
\textbf{Camera pose estimation across distractor ratios.}
ATE and RPE$_{\mathrm{t}}$ are in cm (RealX3D) or \% of the median GT source-camera distance (On-the-go, RobustNeRF); RPE$_{\mathrm{r}}$ is in degrees.
\legendbox{bestcell}{Best} and \legendbox{secondcell}{second-best} results per dataset are shaded.
}
\label{tab:supp_full_pose}
\setlength{\aboverulesep}{0.5pt}
\setlength{\belowrulesep}{0.5pt}
\resizebox{\textwidth}{!}{%
\begin{tabular}{l|ccc|ccc|ccc|ccc}
\toprule
\multirow{2}{*}{Method}
& \multicolumn{3}{c|}{20\%}
& \multicolumn{3}{c|}{40\%}
& \multicolumn{3}{c|}{60\%}
& \multicolumn{3}{c}{Avg.} \\
& ATE$\downarrow$ & RPE$_{\mathrm{t}}\downarrow$ & RPE$_{\mathrm{r}}\downarrow$
& ATE$\downarrow$ & RPE$_{\mathrm{t}}\downarrow$ & RPE$_{\mathrm{r}}\downarrow$
& ATE$\downarrow$ & RPE$_{\mathrm{t}}\downarrow$ & RPE$_{\mathrm{r}}\downarrow$
& ATE$\downarrow$ & RPE$_{\mathrm{t}}\downarrow$ & RPE$_{\mathrm{r}}\downarrow$ \\
\midrule
\dsetrow{RealX3D~\cite{liu2026realx3d}}
\midrule
Fast3R~\cite{yang2025fast3r}
& 2.05 & 3.16 & 0.550
& 2.28 & 3.67 & 0.570
& 2.21 & 3.36 & 0.501
& 2.18 & 3.39 & 0.540 \\
VGGT~\cite{wang2025vggt}
& 0.796 & 1.20 & 0.188
& 0.882 & 1.38 & 0.194
& 0.867 & 1.32 & 0.184
& 0.848 & 1.30 & 0.189 \\
$\pi^3$~\cite{wang2026pi}
& 0.737 & 1.16 & 0.191
& 0.847 & 1.36 & 0.201
& 0.987 & 1.57 & 0.192
& 0.857 & 1.37 & 0.195 \\
DA3~\cite{lin2025depth}
& \multicolumn{1}{|c}{\second{0.454}} & \second{0.820} & \multicolumn{1}{c|}{\second{0.147}}
& \multicolumn{1}{|c}{\second{0.560}} & \best{0.958} & \multicolumn{1}{c|}{\second{0.153}}
& \multicolumn{1}{|c}{\best{0.484}} & \best{0.777} & \multicolumn{1}{c|}{\second{0.146}}
& \multicolumn{1}{|c}{\second{0.499}} & \best{0.852} & \second{0.149} \\
VGTW~\cite{pan2026visual_vgtw}
& 0.932 & 1.39 & 0.231
& 1.07 & 1.61 & 0.234
& 1.03 & 1.55 & 0.231
& 1.01 & 1.51 & 0.232 \\
\midrule
\textbf{Ours}
& \multicolumn{1}{|c}{\best{0.407}} & \best{0.818} & \multicolumn{1}{c|}{\best{0.137}}
& \multicolumn{1}{|c}{\best{0.550}} & \second{0.963} & \multicolumn{1}{c|}{\best{0.144}}
& \multicolumn{1}{|c}{\second{0.490}} & \second{0.808} & \multicolumn{1}{c|}{\best{0.138}}
& \multicolumn{1}{|c}{\best{0.482}} & \second{0.863} & \best{0.140} \\
\midrule
\dsetrow{On-the-go~\cite{ren2024nerf_onthego}}
\midrule
Fast3R~\cite{yang2025fast3r}
& 8.75 & 14.5 & 4.11
& 9.37 & 15.2 & 3.37
& 12.2 & 22.3 & 7.43
& 10.1 & 17.3 & 4.97 \\
VGGT~\cite{wang2025vggt}
& 1.37 & 2.42 & 0.523
& 1.56 & 2.82 & 0.433
& 1.87 & 3.39 & 0.463
& 1.60 & 2.88 & 0.473 \\
$\pi^3$~\cite{wang2026pi}
& 1.37 & 2.38 & 0.459
& 1.69 & 2.80 & 0.376
& 1.87 & 3.26 & 0.415
& 1.64 & 2.81 & 0.417 \\
DA3~\cite{lin2025depth}
& \multicolumn{1}{|c}{\second{0.859}} & \second{1.57} & \multicolumn{1}{c|}{\second{0.338}}
& \multicolumn{1}{|c}{\second{0.957}} & \second{1.65} & \multicolumn{1}{c|}{\second{0.270}}
& \multicolumn{1}{|c}{\second{1.17}} & \second{2.11} & \multicolumn{1}{c|}{\best{0.305}}
& \multicolumn{1}{|c}{\second{0.994}} & \second{1.78} & \second{0.304} \\
VGTW~\cite{pan2026visual_vgtw}
& 1.55 & 2.83 & 0.674
& 1.71 & 3.25 & 0.541
& 2.01 & 3.71 & 0.580
& 1.76 & 3.26 & 0.598 \\
\midrule
\textbf{Ours}
& \multicolumn{1}{|c}{\best{0.780}} & \best{1.40} & \multicolumn{1}{c|}{\best{0.321}}
& \multicolumn{1}{|c}{\best{0.863}} & \best{1.48} & \multicolumn{1}{c|}{\best{0.254}}
& \multicolumn{1}{|c}{\best{1.12}} & \best{1.97} & \multicolumn{1}{c|}{\second{0.328}}
& \multicolumn{1}{|c}{\best{0.921}} & \best{1.62} & \best{0.301} \\
\midrule
\dsetrow{RobustNeRF~\cite{sabour2023robustnerf}}
\midrule
Fast3R~\cite{yang2025fast3r}
& 5.62 & 12.1 & 2.88
& 9.40 & 20.0 & 3.88
& 12.4 & 24.2 & 4.36
& 9.12 & 18.8 & 3.71 \\
VGGT~\cite{wang2025vggt}
& 0.964 & 1.72 & 0.417
& 0.977 & 1.85 & 0.448
& 0.910 & 1.71 & 0.520
& 0.950 & 1.76 & 0.462 \\
$\pi^3$~\cite{wang2026pi}
& \multicolumn{1}{|c}{\second{0.832}} & \second{1.56} & \multicolumn{1}{c|}{\second{0.325}}
& 0.954 & 1.86 & \multicolumn{1}{c|}{\best{0.313}}
& 0.978 & 1.74 & \multicolumn{1}{c|}{\second{0.348}}
& 0.921 & 1.72 & \second{0.329} \\
DA3~\cite{lin2025depth}
& 0.840 & 1.59 & 0.370
& \multicolumn{1}{|c}{\second{0.918}} & \second{1.79} & 0.493
& \multicolumn{1}{|c}{\second{0.798}} & \second{1.58} & 0.434
& \multicolumn{1}{|c}{\second{0.852}} & \second{1.65} & 0.432 \\
VGTW~\cite{pan2026visual_vgtw}
& 1.26 & 2.26 & 0.733
& 1.41 & 2.63 & 0.706
& 1.32 & 2.54 & 0.830
& 1.33 & 2.47 & 0.756 \\
\midrule
\textbf{Ours}
& \multicolumn{1}{|c}{\best{0.777}} & \best{1.33} & \multicolumn{1}{c|}{\best{0.314}}
& \multicolumn{1}{|c}{\best{0.725}} & \best{1.34} & \multicolumn{1}{c|}{\second{0.335}}
& \multicolumn{1}{|c}{\best{0.636}} & \best{1.19} & \multicolumn{1}{c|}{\best{0.301}}
& \multicolumn{1}{|c}{\best{0.713}} & \best{1.29} & \best{0.317} \\
\bottomrule
\end{tabular}%
}
\end{table*}

\subsection{Evaluation Details}
\label{sec:supp_eval}
We evaluate on eight RealX3D scenes, twelve NeRF On-the-go scenes, and four RobustNeRF scenes, applying \ourmodel without any benchmark-specific fine-tuning.
For each scene, we sample $N=10$ source views, of which 2, 4, or 6 contain distractors and the rest are clean, yielding distractor ratios of 20\%, 40\%, and 60\%.
In each group, the first source camera is chosen at random, and the remaining cameras are selected by a deterministic pose-based procedure that encourages viewpoint diversity while keeping the views overlapping; the distractor-containing views are then assigned at random according to the given ratio.
Input images are resized so that the longer side is 504 pixels while preserving the aspect ratio, with the camera intrinsics adjusted accordingly.
We additionally provide a single held-out target view ($M=1$) located within the source cameras, conditioned only on its camera pose without its RGB image, and only the completed source features are decoded for evaluation.
Metrics in the main tables are computed over the full valid regions of all ten source views, and we also evaluate within the distractor regions on RealX3D and \ourdataset (\cref{sec:supp_results}).
RealX3D provides reference geometry, metric depth, and camera poses, enabling point-map, depth, and pose evaluation, whereas NeRF On-the-go and RobustNeRF are evaluated on camera poses only.
For RealX3D, we automatically annotate distractor masks by computing pixel differences between each corrupted source image and its paired clean image to extract rough distractor boundaries, followed by refinement with SAM~\cite{kirillov2023segment}.
For NeRF On-the-go and RobustNeRF, which lack full clean-distractor image pairs, distractor masks are only needed for the single-scene threshold analysis and qualitative visualizations, and are manually annotated with SAM~\cite{kirillov2023segment}.
These masks define the distractor regions for evaluation, analysis, and visualization, and on RealX3D are also given as inputs to the mask-guided inpainting baselines.
For point-map evaluation, predicted point maps are aligned to the reference geometry by a Sim(3) transformation estimated between the predicted and ground-truth camera centers, without ICP refinement.
Both point clouds are then voxelized at 5\,mm, and we report accuracy (Acc), the mean distance from predicted to reference points, completeness (Comp), the mean distance from reference to predicted points, and their average (Overall).
No confidence filtering is applied unless it is part of a method's default setting.
Throughout our experiments, we evaluate the VGGT-based variant of VGTW~\cite{pan2026visual_vgtw}.
For methods that discard points, such as the filtering-based variants of VGTW, the removed pixels have no predicted depth.
We set their depth to zero, so that each such pixel incurs an AbsRel of 1 and counts as a failure for $\delta_1$, and we report the fraction of valid pixels with a prediction as coverage.

\section{Extended Experimental Results}
\label{sec:supp_results}

\subsection{Additional Quantitative Results}
\label{sec:supp_results_ours}

\paragrapht{Full camera pose results.}
\Cref{tab:supp_full_pose} reports the per-ratio camera pose results on RealX3D, NeRF On-the-go, and RobustNeRF, whose averages are summarized in \cref{tab:pose_avg} of the main paper.
\ourmodel achieves the lowest average ATE on all three datasets and ranks first or second in most metrics across distractor ratios, whereas baselines such as Fast3R and VGTW incur substantially larger errors, degrading markedly as distractors increase on On-the-go.
DA3 remains competitive on RealX3D, particularly in RPE$_{\mathrm{t}}$, since \ourmodel builds on its frozen geometry decoder, but \ourmodel improves average ATE and RPE$_{\mathrm{r}}$, achieving the lowest RPE$_{\mathrm{r}}$ across all distractor ratios.

% Table 9
\begin{table*}[t]
\centering
\caption{
\textbf{Point map estimation within distractor regions on RealX3D~\cite{liu2026realx3d}.}
We evaluate all 72 groups by rendering each method's multi-view point cloud into the source views and back-projecting valid depths within the distractor regions.
Precision, recall, and F-score use a 5\,cm threshold, and Cov.\ denotes the percentage of pixels with valid predictions.
All values are in \%.
\legendbox{bestcell}{Best} and \legendbox{secondcell}{second-best} results are shaded.
}
\label{tab:realx3d_distractor_region}
\resizebox{\textwidth}{!}{%
\begin{tabular}{l|cccc|cccc|cccc|cccc}
\toprule
\multirow{2}{*}{Method}
& \multicolumn{4}{c|}{20\%}
& \multicolumn{4}{c|}{40\%}
& \multicolumn{4}{c|}{60\%}
& \multicolumn{4}{c}{Avg.} \\
\cmidrule(lr){2-5} \cmidrule(lr){6-9}
\cmidrule(lr){10-13} \cmidrule(lr){14-17}
& Prec.$\uparrow$ & Rec.$\uparrow$ & F-score$\uparrow$ & Cov.$\uparrow$
& Prec.$\uparrow$ & Rec.$\uparrow$ & F-score$\uparrow$ & Cov.$\uparrow$
& Prec.$\uparrow$ & Rec.$\uparrow$ & F-score$\uparrow$ & Cov.$\uparrow$
& Prec.$\uparrow$ & Rec.$\uparrow$ & F-score$\uparrow$ & Cov.$\uparrow$ \\
\midrule
Fast3R~\cite{yang2025fast3r}
& 24.2 & 40.9 & 29.8 & 98.6
& 24.3 & 50.4 & 32.3 & 98.6
& 22.3 & 49.7 & 30.0 & 98.7
& 23.6 & 47.0 & 30.7 & 98.6 \\
VGGT~\cite{wang2025vggt}
& 20.1 & 26.8 & 22.4 & 100
& 19.0 & 26.3 & 21.2 & 100
& 15.7 & 27.2 & 19.2 & 100
& 18.3 & 26.8 & 20.9 & 100 \\
$\pi^3$~\cite{wang2026pi}
& 18.5 & 42.3 & 24.8 & 100
& 19.4 & 44.8 & 26.2 & 100
& 17.2 & 42.5 & 23.7 & 100
& 18.4 & 43.2 & 24.9 & 100 \\
DA3~\cite{lin2025depth}
& 23.6 & 31.6 & 26.3 & 100
& 23.5 & 34.9 & 26.7 & 100
& 22.0 & 34.8 & 25.6 & 100
& 23.1 & 33.8 & 26.2 & 100 \\
VGTW~\cite{pan2026visual_vgtw}
& \multicolumn{1}{|c}{\second{78.5}} & \second{60.9} & \second{68.4} & 72.6
& \multicolumn{1}{|c}{\second{72.5}} & \second{58.8} & \second{64.6} & 77.2
& \multicolumn{1}{|c}{\second{73.0}} & \second{61.7} & \second{66.8} & 81.4
& \multicolumn{1}{|c}{\second{74.7}} & \second{60.5} & \second{66.6} & 77.0 \\
\midrule
\textbf{Ours}
& \multicolumn{1}{|c}{\best{81.8}} & \best{86.1} & \best{83.8} & 100
& \multicolumn{1}{|c}{\best{76.3}} & \best{81.3} & \best{78.5} & 100
& \multicolumn{1}{|c}{\best{73.8}} & \best{83.5} & \best{78.1} & 100
& \multicolumn{1}{|c}{\best{77.3}} & \best{83.6} & \best{80.2} & 100 \\
\bottomrule
\end{tabular}%
}
\end{table*}

\paragrapht{Evaluation within distractor regions on RealX3D.}
To verify that \ourmodel indeed completes the regions occluded by distractors, beyond the full-image evaluation in the main paper, we further evaluate reconstruction only within the distractor regions on RealX3D, whose masks are obtained as described in \cref{sec:supp_eval}.
Within these regions, mean distance-based metrics (Acc and Comp) can be misleading: Acc is averaged only over the predicted points, so a method that discards uncertain points is not penalized for its missing predictions and can even obtain a lower error, while both metrics are easily dominated by a few large outliers.
We therefore adopt threshold-based precision, recall, and F-score, following standard 3D reconstruction benchmarks~\cite{knapitsch2017tanks}.
Precision measures the fraction of predicted points within 5\,cm of the reference, while recall measures the fraction of reference points recovered within 5\,cm, directly penalizing unpredicted pixels and holes.
Their harmonic mean, the F-score, is thus high only when the occluded static surfaces are reconstructed both accurately and completely.

As shown in \cref{tab:realx3d_distractor_region}, feed-forward baselines reconstruct the distractors as part of the scene, yielding precision below 25\% and F-scores of at most 30.7\% on average.
VGTW suppresses the distractors, but it removes points rather than recovering the underlying surfaces, leaving 23\% of the pixels without valid predictions on average; consequently, its recall remains around 60\% at every ratio.
In contrast, \ourmodel predicts geometry for every pixel in these regions and achieves the best precision, recall, and F-score at every distractor ratio.
On average, it improves recall from 60.5\% to 83.6\% and F-score from 66.6\% to 80.2\% over VGTW, while also attaining higher precision (77.3\% vs.\ 74.7\%).
This shows that the gain in completeness does not come at the cost of accuracy, as the surfaces that \ourmodel recovers behind the distractors remain geometrically faithful to the reference.
Moreover, although fewer clean views observe the occluded regions at higher distractor ratios, \ourmodel maintains recall above 81\% and F-score above 78\% across all ratios, demonstrating its robustness to heavy distractor contamination.

% Table 10
\begin{table}[t]
\centering
\caption{\textbf{Evaluation on \ourdataset.}
We evaluate on the validation set over the full input views and within the distractor regions, averaging equally across groups.
Filtered VGTW point clouds are re-rendered for evaluation.
Distances are in cm; coverage, precision, recall, and F-score are in \%.
Precision, recall, and F-score use a 5\,cm threshold.
\legendbox{bestcell}{Best} and \legendbox{secondcell}{second-best} results are shaded, excluding coverage.}
\label{tab:eval_distract3D}
\resizebox{\linewidth}{!}{
\begin{tabular}{l|ccc|c}
\toprule
\multicolumn{5}{c}{\textbf{Full input views}} \\
\midrule
Method & Acc$\downarrow$ & Comp$\downarrow$ & Overall$\downarrow$ & Coverage$\uparrow$ \\
\midrule
Fast3R~\cite{yang2025fast3r}
& 17.56 & 23.58 & 20.57 & 99.99 \\
VGGT~\cite{wang2025vggt}
& 5.09 & 2.69 & 3.89 & 100.00 \\
$\pi^3$~\cite{wang2026pi}
& 6.70 & 3.92 & 5.31 & 100.00 \\
DA3~\cite{lin2025depth}
& 4.85 & \second{2.21} & \multicolumn{1}{c|}{\second{3.53}} & 100.00 \\
VGTW~\cite{pan2026visual_vgtw}
& \multicolumn{1}{|c}{\second{3.96}} & 16.23 & 10.10 & 72.96 \\
\midrule
\textbf{Ours}
& \multicolumn{1}{|c}{\best{1.74}} & \best{1.60} & \multicolumn{1}{c|}{\best{1.67}} & 100.00 \\
\midrule
\multicolumn{5}{c}{\textbf{Distractor regions}} \\
\midrule
Method & Precision$\uparrow$ & Recall$\uparrow$ & F-score@5cm$\uparrow$ & Coverage$\uparrow$ \\
\midrule
Fast3R~\cite{yang2025fast3r}
& 5.48 & 8.72 & 5.81 & 99.92 \\
VGGT~\cite{wang2025vggt}
& 4.75 & 10.06 & 5.51 & 100.00 \\
$\pi^3$~\cite{wang2026pi}
& 3.76 & 7.59 & 4.27 & 100.00 \\
DA3~\cite{lin2025depth}
& 4.14 & 12.18 & 5.28 & 100.00 \\
VGTW~\cite{pan2026visual_vgtw}
& \multicolumn{1}{|c}{\second{87.97}} & \second{74.57}
& \multicolumn{1}{c|}{\second{79.07}} & 68.10 \\
\midrule
\textbf{Ours}
& \multicolumn{1}{|c}{\best{89.51}} & \best{90.55}
& \multicolumn{1}{c|}{\best{89.98}} & 100.00 \\
\bottomrule
\end{tabular}}
\end{table}

\paragrapht{Evaluation on \ourdataset.}
We further evaluate reconstruction over both the full input views and the distractor regions, using the ground-truth distractor masks provided by \ourdataset.
On the held-out validation set, we report Acc, Comp, Overall, and coverage over the full input views, and precision, recall, F-score, and coverage within the distractor regions, where threshold-based metrics directly penalize unpredicted pixels as missed surfaces.
As shown in \cref{tab:eval_distract3D}, \ourmodel achieves the lowest error on the full input views, reducing the Overall error from 3.53\,cm of the best baseline to 1.67\,cm.
Within the distractor regions, feed-forward baselines reconstruct the distractors as part of the scene, yielding F-scores below 6\%.
VGTW suppresses the distractors with high precision, but discards points instead of recovering the surfaces behind them, covering only 68.1\% of the regions and limiting its recall to 74.6\%.
In contrast, \ourmodel predicts every pixel and achieves the best precision, recall, and F-score, improving recall to 90.6\% and F-score to 90.0\% while also attaining higher precision than VGTW (89.5\% vs.\ 88.0\%).
This shows that \ourmodel does not merely remove distractors but accurately completes the occluded static surfaces behind them.
Since \ourmodel is trained on \ourdataset, we use this evaluation primarily to analyze reconstruction within the distractor regions, complementing the main paper. Notably, despite being trained only on synthetic data, \ourmodel generalizes well to real-world scenes, as demonstrated by its consistent gains on RealX3D both over the full images and within the distractor regions.

% Table 11
\begin{table*}[t]
\centering
\caption{\textbf{Evaluation with all-clean inputs on RealX3D~\cite{liu2026realx3d}.}
We compare the original inputs containing 20/40/60\% distractor views (Mixed) with all-clean inputs, in which distractor-containing views are replaced by their clean counterparts from the same cameras.
Results are averaged over the same 72 evaluation groups.
\ourmodel{} uses adaptive inference in both settings.
Point-map errors, ATE, and RPE translation are in cm; RPE rotation is in degrees; $\delta_1$ is in percent.
\legendbox{bestcell}{Better} results are shaded.}
\label{tab:supp_all_clean}
\small
\begin{tabular}{ll|ccc|cc|ccc}
\toprule
\multirow{2}{*}{Input}
& \multirow{2}{*}{Method}
& \multicolumn{3}{c|}{3D Point Map}
& \multicolumn{2}{c|}{Depth}
& \multicolumn{3}{c}{Pose} \\
& & Acc$\downarrow$ & Comp$\downarrow$ & Overall$\downarrow$
& AbsRel$\downarrow$ & $\delta_1\uparrow$
& ATE$\downarrow$
& RPE$_{\mathrm{t}}\downarrow$
& RPE$_{\mathrm{r}}\downarrow$ \\
\midrule
\multirow{2}{*}{Mixed}
& DA3~\cite{lin2025depth}
& 6.04 & \best{2.39} & 4.22
& 0.049 & 93.6
& 0.499 & \best{0.852} & 0.149 \\
& \textbf{\ourmodel{} (Ours)}
& \multicolumn{1}{|c}{\best{3.52}}
& 2.45
& \multicolumn{1}{c|}{\best{2.98}}
& \multicolumn{1}{|c}{\best{0.026}}
& \multicolumn{1}{c|}{\best{97.6}}
& \multicolumn{1}{|c}{\best{0.482}}
& 0.863 & \best{0.140} \\
\midrule
\multirow{2}{*}{All-clean}
& DA3~\cite{lin2025depth}
& \multicolumn{1}{|c}{\best{3.07}} & \best{2.48} & \multicolumn{1}{c|}{\best{2.77}}
& \multicolumn{1}{|c}{\best{0.022}} & \multicolumn{1}{c|}{\best{98.3}}
& \multicolumn{1}{|c}{\best{0.282}} & \best{0.528} & \best{0.117} \\
& \textbf{\ourmodel{} (Ours)}
& 3.11
& 2.52
& 2.81
& \multicolumn{1}{|c}{\best{0.022}}
& \multicolumn{1}{c|}{\best{98.3}}
& 0.304
& 0.555 & 0.119 \\
\bottomrule
\end{tabular}%
\end{table*}

\begin{figure}[t!]
  \centering
  \includegraphics[width=\linewidth]{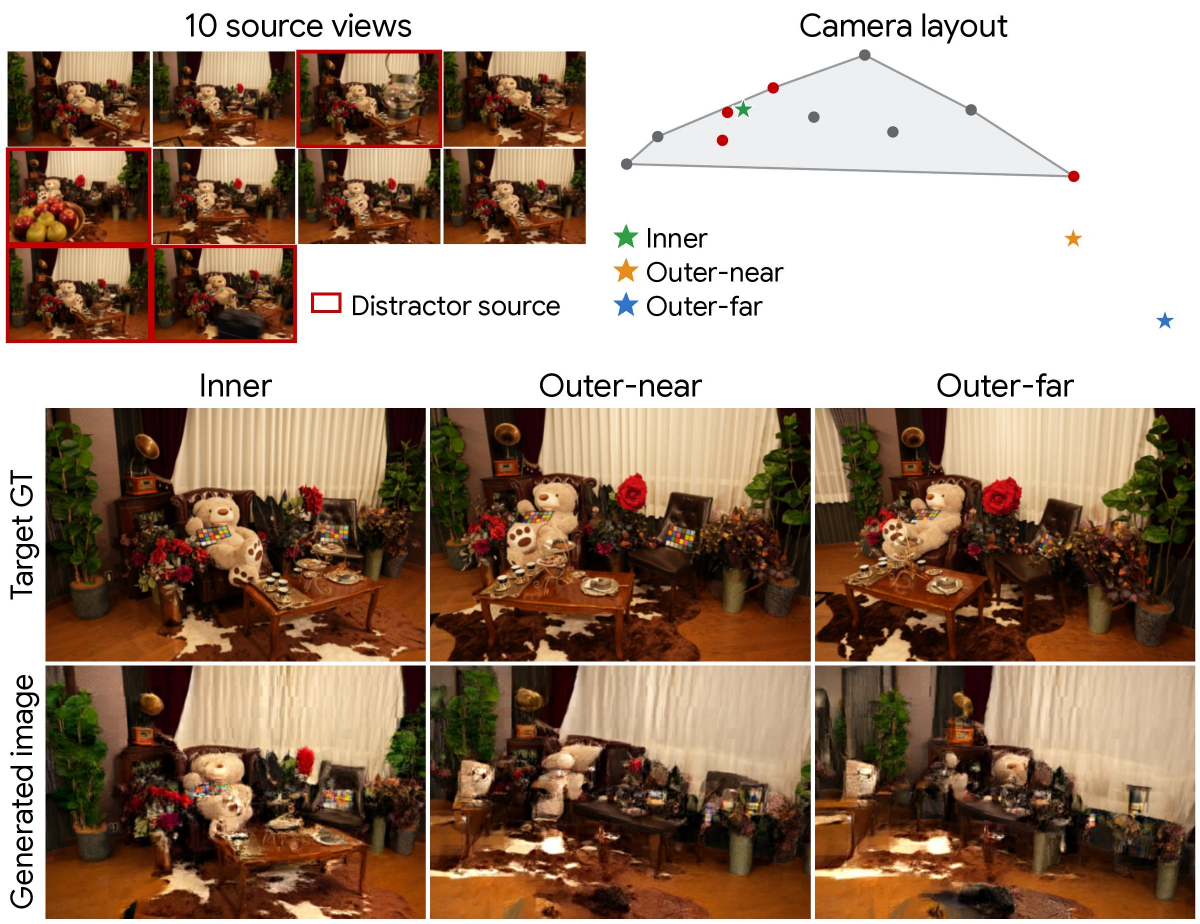}
  \caption{\textbf{Effect of target-view position on novel view synthesis.}
Given ten source views, including distractor-containing ones (red borders, top left), we place the target camera inside (Inner), slightly outside (Outer-near), or far outside (Outer-far) the convex hull of the source cameras (top right).
The generated images (bottom) deviate more from the ground-truth targets (middle) as the target moves away from the source cameras.}
\label{fig:target_conditioning_chocolate}
\end{figure}

\subsection{Evaluation with All Clean Inputs}
\label{sec:supp_clean_inputs}
We evaluate DA3 and \ourmodel{} in an oracle setting with all-clean inputs on the same 72 RealX3D evaluation groups.
Each distractor-containing source image is replaced with its paired clean image, while the source cameras, view order, and target pose are kept unchanged.
As shown in \cref{tab:supp_all_clean}, \ourmodel{} remains close to DA3 when distractors are absent.
The Overall point-map error is 2.81\,cm for \ourmodel{} versus 2.77\,cm for DA3, a difference of approximately 0.04\,cm.
Depth accuracy is also comparable: both methods achieve an AbsRel of 0.022 and a $\delta_1$ accuracy of 98.3\% at the reported precision.
Camera pose errors remain close, with ATE values of 0.304 versus 0.282\,cm, RPE$_{\mathrm{t}}$ values of 0.555 versus 0.528\,cm, and RPE$_{\mathrm{r}}$ values of 0.119 versus 0.117$^\circ$ for \ourmodel{} and DA3, respectively.
On these clean inputs, source patch tokens require only 5.12 updates on average, close to the minimum update budget, and 99.97\% terminate before the final update.
These results suggest that adaptive inference limits unnecessary feature modification when distractors are absent, largely preserving DA3's geometric reconstruction and camera pose accuracy.
Together with the improvements under mixed inputs, this supports the use of \ourmodel{} for distractor robustness while retaining near-baseline performance on clean inputs.

\subsection{Effect of Target-View Conditioning}
\label{sec:supp_target_cond}

% Table 12
\begin{table}[t]
  \centering
  \caption{\textbf{Reconstruction and NVS quality under different target-view conditions.}
  Results are averaged over the same 42 source groups.
  Point-map metrics are computed on the ten source views, and NVS metrics use the corresponding held-out clean target reference for each position.
  Point-map errors are in cm, and PSNR is in dB.
  \legendbox{bestcell}{Best} and \legendbox{secondcell}{second-best} results are shaded.}
  \label{tab:target_conditioning_nvs}
  \resizebox{\linewidth}{!}{%
  \begin{tabular}{l|ccc|ccc}
    \toprule
    \multirow{2}{*}{\begin{tabular}[c]{@{}l@{}}Target\\position\end{tabular}}
    & \multicolumn{3}{c|}{Source reconstruction}
    & \multicolumn{3}{c}{Novel view synthesis} \\
    \cmidrule(lr){2-4} \cmidrule(lr){5-7}
    & Acc$\downarrow$ & Comp$\downarrow$ & Overall$\downarrow$
    & PSNR$\uparrow$ & SSIM$\uparrow$ & LPIPS$\downarrow$ \\
    \midrule
    Inner
    & \multicolumn{1}{|c}{\best{3.64}} & \best{2.59} & \multicolumn{1}{c|}{\best{3.12}}
    & \multicolumn{1}{|c}{\best{13.7}} & \best{0.291} & \best{0.405} \\
    Outer-near
    & \multicolumn{1}{|c}{\second{3.65}} & \second{2.61} & \multicolumn{1}{c|}{\second{3.13}}
    & \multicolumn{1}{|c}{\second{13.2}} & \second{0.288} & \second{0.448} \\
    Outer-far
    & 3.69 & 2.64 & 3.17
    & 12.7 & 0.267 & 0.507 \\
    \bottomrule
  \end{tabular}}
\end{table}

\paragrapht{Setup.}
In \ourmodel, the target view serves as an auxiliary branch: predicting its features during training encourages the network to reason about cross-view geometry, rather than to perform photorealistic view synthesis, and the target features are not decoded for reconstruction at inference.
We examine whether the pose of this auxiliary target affects the reconstruction of the source views.
Keeping the ten source images fixed, we place a held-out target camera inside (Inner), slightly outside (Outer-near), or far outside (Outer-far) the convex hull of the source cameras, as illustrated in \cref{fig:target_conditioning_chocolate}.
From the 72 RealX3D evaluation groups, we evaluate the 42 groups for which valid held-out test views exist at all three target positions, using full 50-step integration, with the target images used only as evaluation references.

\paragrapht{Results.}
As shown in \cref{tab:target_conditioning_nvs}, the Overall error of source-view reconstruction varies by less than 0.06\,cm across the three positions, showing that reconstruction remains stable regardless of where the target is placed.
In contrast, as illustrated in \cref{fig:target_conditioning_chocolate}, synthesis quality degrades as the target moves from interpolation to extrapolation, since an extrapolated viewpoint observes more regions unseen in any source view.
Consistent with its auxiliary role during training (\cref{tab:realx3d_ablation} of the main paper), the NVS branch primarily benefits cross-view geometry rather than extrapolated view synthesis.
We therefore place the target inside the convex hull by default.

% Table 13
\begin{table*}[t]
\centering
\caption{
\textbf{Inference efficiency and reconstruction quality on RealX3D~\cite{liu2026realx3d}.}
Runtime is measured on a single NVIDIA RTX 5880 Ada GPU; Total includes feature encoding and decoding.
Quality metrics are averaged over 72 groups across 20/40/60\% distractor ratios.
Point-map errors, ATE, and RPE translation are in cm; RPE rotation is in degrees; $\delta_1$ is in \%.
\legendbox{bestcell}{Better} quality metrics are shaded.
}
\label{tab:inference_efficiency}
\resizebox{\textwidth}{!}{%
\begin{tabular}{l|cc|ccc|cc|ccc}
\toprule
\multirow{2}{*}{Inference setting}
& \multicolumn{2}{c|}{Runtime (s)}
& \multicolumn{3}{c|}{3D Point Map}
& \multicolumn{2}{c|}{Depth}
& \multicolumn{3}{c}{Pose} \\
\cmidrule(lr){2-3}
\cmidrule(lr){4-6}
\cmidrule(lr){7-8}
\cmidrule(lr){9-11}
& Flow$\downarrow$
& Total$\downarrow$
& Acc$\downarrow$
& Comp$\downarrow$
& Overall$\downarrow$
& AbsRel$\downarrow$
& $\delta_1\uparrow$
& ATE$\downarrow$
& RPE$_{\mathrm{t}}\downarrow$
& RPE$_{\mathrm{r}}\downarrow$ \\
\midrule
Full, 50 steps
& 85.87 & 87.65
& 3.78 & 2.77 & 3.28
& 0.027 & 97.6
& 0.501 & 0.869 & 0.150 \\
\textbf{Adaptive, $\leq$50 steps (Ours)}
& 21.66 & 23.42
& \multicolumn{1}{|c}{\best{3.52}} & \best{2.45} & \multicolumn{1}{c|}{\best{2.98}}
& \multicolumn{1}{|c}{\best{0.026}} & 97.6
& \multicolumn{1}{|c}{\best{0.482}} & \best{0.863} & \best{0.140} \\
\bottomrule
\end{tabular}%
}
\end{table*}

\subsection{Analysis of Adaptive Inference}
\label{sec:supp_adaptive}
\Cref{tab:inference_efficiency} compares adaptive inference with full 50-step integration on RealX3D. Runtime is measured on a single NVIDIA RTX 5880 Ada GPU with ten source views and one target view at $336\times504$, including feature encoding, flow integration, and decoding.
Adaptive inference is $3.7\times$ faster while improving point-map accuracy and completeness, depth AbsRel, and camera pose errors, with $\delta_1$ unchanged.
We hypothesize that converged static tokens already have accurate endpoint predictions, so extrapolating to them directly avoids the errors accumulated over the remaining Euler steps, while distractor tokens continue to be refined beyond the initial five steps.
Moreover, since token-wise early stopping lowers per-step cost through sparse token updates, it is orthogonal to step-reduction techniques such as flow or consistency distillation and can be combined with them for further acceleration.

\subsection{Feature Completion in VAE Latent Space}
\label{sec:supp_vae_completion}

To examine whether completing features in a geometry foundation model is preferable to completing them in an image autoencoder, we train DiFF3R$_{\text{VAE}}$, a variant that performs flow-matching completion in the latent space of a frozen SD3.5 VAE.
It encodes each view independently, decodes the completed source latents to RGB, and passes the restored images through frozen DA3 for geometry estimation.
We compare it with \ourmodel and DiFF3R$_{\text{base}}$, which is trained without the NVS and SupCon objectives, on the same RealX3D groups as the main experiments, using full 50-step integration for all variants.

As shown in \cref{tab:vae_completion}, both DA3-space variants outperform DiFF3R$_{\text{VAE}}$ across all point-map and depth metrics.
Even DiFF3R$_{\text{base}}$ reduces the Overall error from 5.04 to 3.44\,cm and depth AbsRel from 0.044 to 0.030, indicating that the advantage stems from the feature space rather than the additional objectives, which further improve the results to 3.28\,cm and 0.027.
We attribute this to the properties revealed by the linear probing analysis (\cref{sec:supp_linear_probe}): DA3 features already expose view-inconsistent content and encode cross-view geometry, whereas independently encoded VAE latents provide neither, leaving the completion network to learn multi-view context from compression latents.
In addition, DA3-space completion directly feeds the remaining geometry network, avoiding an intermediate RGB reconstruction whose errors propagate to geometry estimation.
These results confirm that the DA3 feature space is a more suitable domain than image latent spaces for distractor-free multi-view completion.

% Table 14
\begin{table}[t]
\centering
\caption{
\textbf{Completion in VAE versus DA3 feature space on RealX3D~\cite{liu2026realx3d}.}
Results are averaged over the 20/40/60\% distractor ratios.
All variants use full 50-step integration without adaptive inference.
DiFF3R$_{\text{base}}$ is trained without the NVS and SupCon objectives.
Point-map errors are in cm and $\delta_1$ is in percent.
\legendbox{bestcell}{Best} and \legendbox{secondcell}{second-best} results are shaded.
}
\label{tab:vae_completion}
\resizebox{\linewidth}{!}{%
\begin{tabular}{l|ccc|cc}
\toprule
\multirow{2}{*}{Method}
& \multicolumn{3}{c|}{3D Point Map}
& \multicolumn{2}{c}{Depth} \\
\cmidrule(lr){2-4}\cmidrule(lr){5-6}
& Acc$\downarrow$ & Comp$\downarrow$ & Overall$\downarrow$
& AbsRel$\downarrow$ & $\delta_1\uparrow$ \\
\midrule
DiFF3R$_{\text{VAE}}$
& 6.61 & 3.47 & 5.04 & 0.044 & 94.8 \\
DiFF3R$_{\text{base}}$
& \multicolumn{1}{|c}{\second{4.08}} & \second{2.80} & \multicolumn{1}{c|}{\second{3.44}} & \multicolumn{1}{|c}{\second{0.030}} & \second{97.2} \\
\textbf{\ourmodel}
& \multicolumn{1}{|c}{\best{3.78}} & \best{2.77} & \multicolumn{1}{c|}{\best{3.28}} & \multicolumn{1}{|c}{\best{0.027}} & \best{97.6} \\
\bottomrule
\end{tabular}%
}
\end{table}

% Table 15
\begin{table*}[t!]
\centering
\caption{\textbf{Comparison with alternative approaches for distractor-free 3D reconstruction.}
We evaluate on RealX3D~\cite{liu2026realx3d} over the full input views, averaged over 20/40/60\% distractor ratios.
VGTW denotes its default setting, which filters out points below the 50th confidence percentile and within its predicted mask; VGTW (mask only) applies only the mask filtering for comparison.
For Easi3R and VGGT4D, predicted dynamic regions are removed.
Inpainting-based methods are given distractor masks (with MVInpainter followed by DA3~\cite{lin2025depth} reconstruction), and 3DGS-based methods use DA3-estimated source cameras.
Distances are in cm, and $\delta_1$ and coverage are in \%.
\legendbox{bestcell}{Best} and \legendbox{secondcell}{second-best} results are shaded.}
\label{tab:supp_quan_others}
\small
\begin{tabular}{llc|ccc|cc|c}
\toprule
\multirow{2}{*}{Category} & \multirow{2}{*}{Method} & \multirow{2}{*}{Extra input}
& \multicolumn{3}{c|}{3D Point Map} & \multicolumn{2}{c|}{Depth} & \multirow{2}{*}{Coverage$\uparrow$} \\
& & & Acc$\downarrow$ & Comp$\downarrow$ & Overall$\downarrow$ & AbsRel$\downarrow$ & $\delta_1\uparrow$ & \\
\midrule
\multirow{2}{*}{Filtering-based} & VGTW~\cite{pan2026visual_vgtw} & \multirow{2}{*}{--} & \multicolumn{1}{|c}{\second{4.16}} & 10.70 & 7.43 & 0.249 & 75.7 & 76.98 \\
& VGTW (mask only) & & 5.44 & 3.65 & 4.55 & 0.089 & 91.8 & 93.95 \\
\midrule
\multirow{2}{*}{\shortstack[l]{Dynamic\\reconstruction}} & Easi3R~\cite{chen2025easi3r} & \multirow{2}{*}{--} & 11.60 & 9.34 & 10.47 & 0.124 & 86.6 & 95.15 \\
& VGGT4D~\cite{hu2026vggt4d} & & 6.18 & 3.90 & 5.04 & 0.098 & 84.9 & 99.00 \\
\midrule
\multirow{2}{*}{Detect-then-inpaint} & MVInpainter~\cite{cao2024mvinpainter} & \multirow{2}{*}{Mask} & 4.56 & \best{2.36} & \multicolumn{1}{c|}{\second{3.46}} & 0.037 & 96.1 & 100.00 \\
& FreeInpaint~\cite{pan2026pose_freeinpaint} & & 4.40 & 3.42 & 3.91 & \multicolumn{1}{|c}{\best{0.025}} & \multicolumn{1}{c|}{\best{98.2}} & 100.00 \\
\midrule
\multirow{2}{*}{3DGS-based} & SpotLessSplats~\cite{sabour2025spotlesssplats} & \multirow{2}{*}{Pose} & 10.08 & 3.22 & 6.65 & 0.062 & 93.4 & 100.00 \\
& DeSplat~\cite{wang2025desplat} & & 9.95 & 2.95 & 6.45 & 0.064 & 93.6 & 100.00 \\
\midrule
Feature completion & \textbf{\ourmodel (Ours)} & -- & \multicolumn{1}{|c}{\best{3.52}} & \second{2.45} & \multicolumn{1}{c|}{\best{2.98}} & \multicolumn{1}{|c}{\second{0.026}} & \multicolumn{1}{c|}{\second{97.6}} & 100.00 \\
\bottomrule
\end{tabular}
\end{table*}

\subsection{Comparison with Alternative Approaches}
\begin{figure*}[t]
  \centering
  % Previous (uncompressed original): \includegraphics[width=\linewidth]{asset/Supp_Fig17_qual_filter_dynamic_d60.pdf}
  \includegraphics[width=\linewidth]{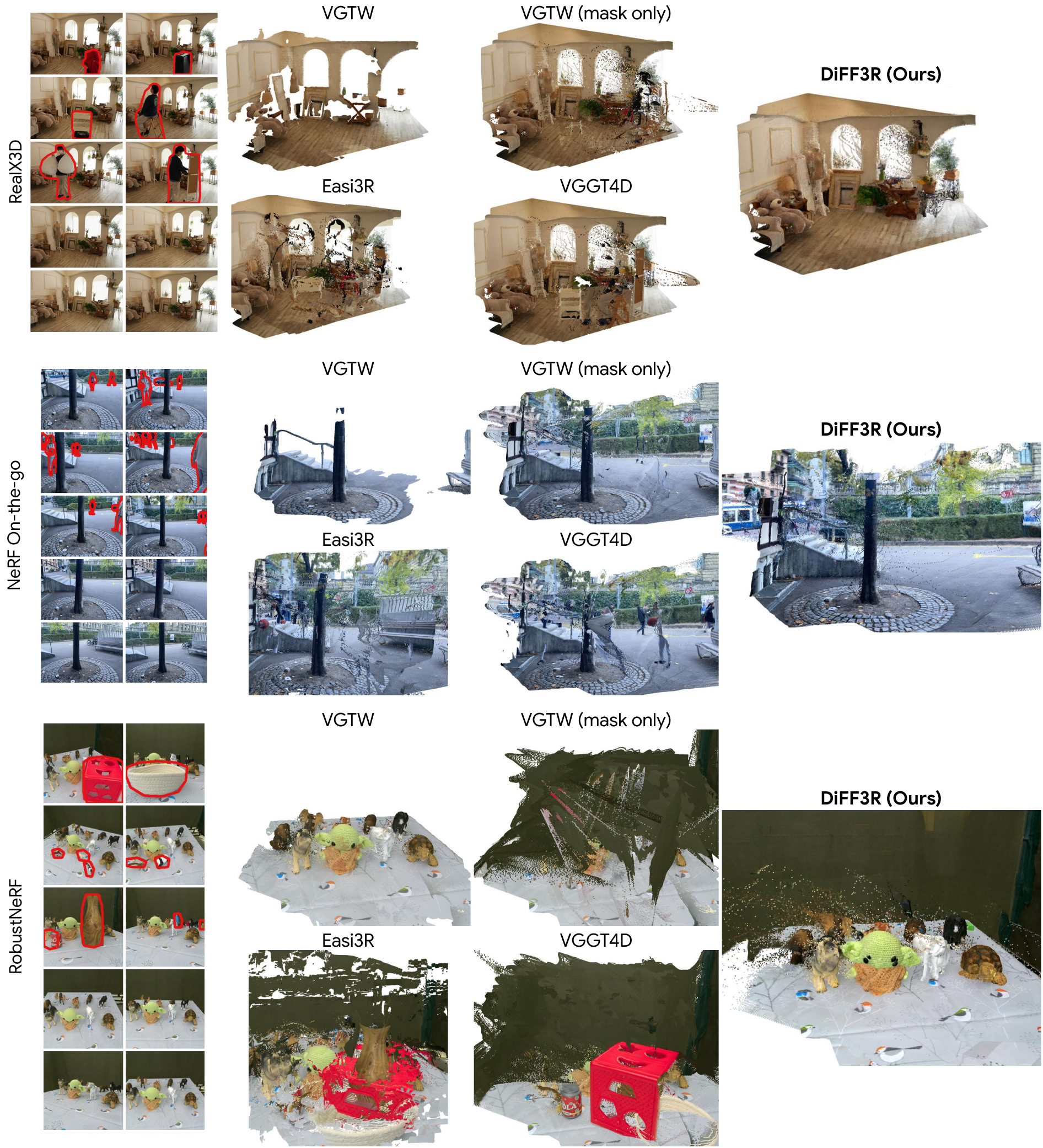}
  \caption{\textbf{Comparison with filtering-based and dynamic reconstruction methods.}
We show scenes with a 60\% distractor ratio from RealX3D~\cite{liu2026realx3d}, NeRF On-the-go~\cite{ren2024nerf_onthego}, and RobustNeRF~\cite{sabour2023robustnerf}, with all ten input views on the left and distractor regions outlined in red.
VGTW variants either discard large static regions or retain distractors, and dynamic reconstruction methods leave distractors or holes.
In contrast, \ourmodel removes distractors and completes the occluded regions.}
\label{fig:supp_qual_filter_dynamic}
\end{figure*}

\begin{figure*}[t]
  \centering
  \includegraphics[width=\linewidth]{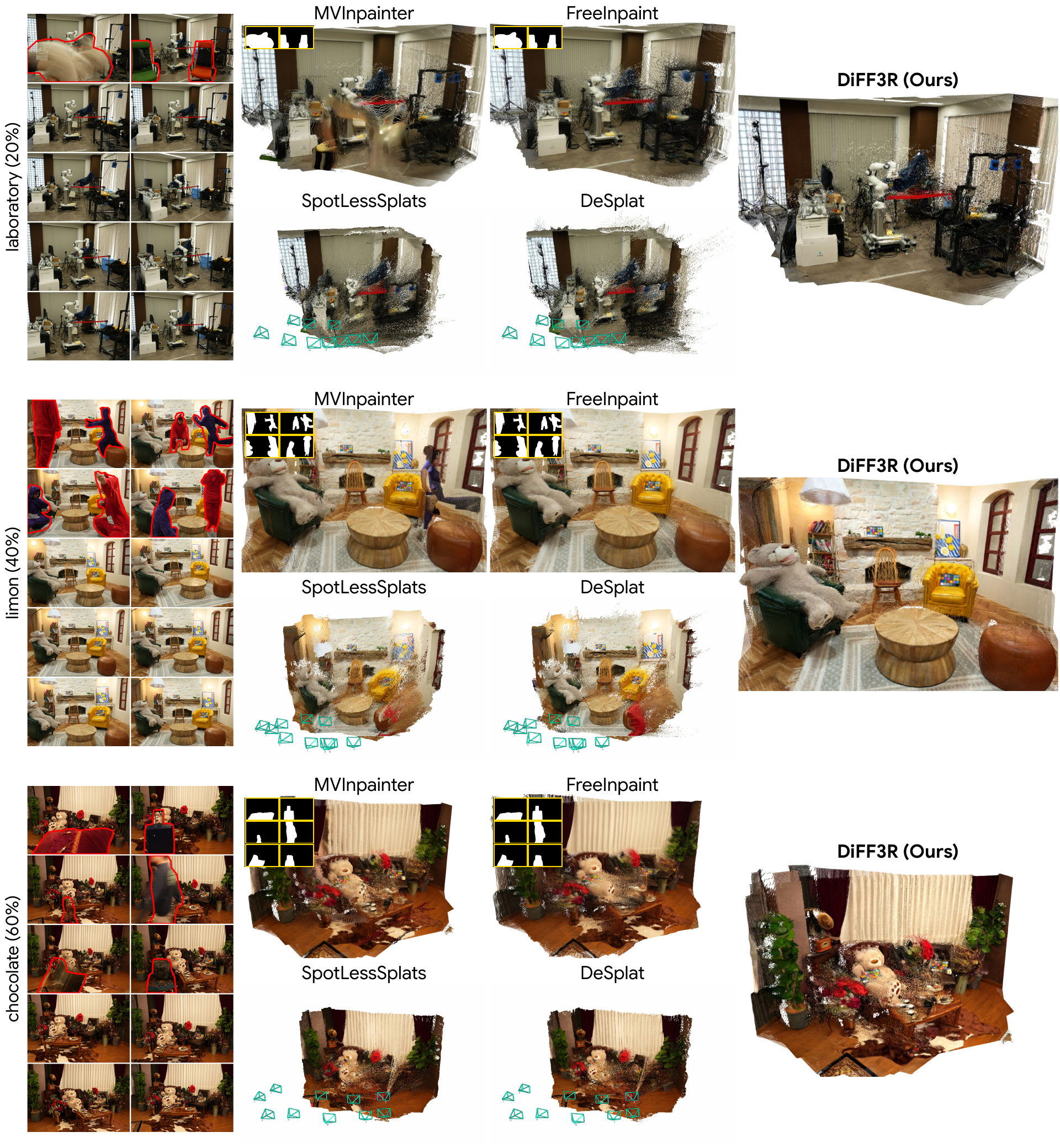}
  \caption{\textbf{Qualitative comparison with detect-then-inpaint pipelines and distractor-free 3DGS methods on RealX3D~\cite{liu2026realx3d}.}
We show scenes with distractor ratios of 20\%, 40\%, and 60\%, with all ten input views on the left.
Inpainting pipelines often leave residual distractors or blurry content in the occluded regions, and per-scene 3DGS optimization with only ten views produces noisy geometry and floating artifacts, whereas \ourmodel removes the distractors and recovers clean and complete geometry without any per-scene optimization.}
\label{fig:supp_qual_inpainting_gs}
\end{figure*}

Beyond the feed-forward reconstruction baselines in the main paper, we compare \ourmodel with alternative strategies for handling distractors: filtering-based methods, which remove distractor points after reconstruction; dynamic scene reconstruction methods, which separate dynamic content from the static scene; detect-then-inpaint methods, which fill masked distractor regions via 2D inpainting before reconstruction or via mask-guided 3D inpainting; and distractor-free 3DGS methods, which suppress distractors through per-scene optimization.
Filtering and dynamic reconstruction only remove the corrupted content and do not recover the static surfaces behind it, while the latter two require additional inputs such as distractor masks or camera poses.
\Cref{tab:supp_quan_others} reports quantitative results on RealX3D, while \cref{fig:supp_qual_filter_dynamic,fig:supp_qual_inpainting_gs} present qualitative comparisons across all four categories.

\paragrapht{Filtering-based methods.}
A natural way to handle distractors is to filter out unreliable points, since feed-forward reconstruction models predict per-pixel confidence along with geometry.
VGTW~\cite{pan2026visual_vgtw} follows this strategy with an auxiliary mask head that predicts distractor masks: in its default setting, we keep the 50\% of points with the highest confidence and further remove the points within the predicted masks.
We additionally evaluate a milder variant that applies only the mask filtering (mask only).
As shown in the top row of each scene in \cref{fig:supp_qual_filter_dynamic}, mask filtering alone leaves residual distractors, whereas the default setting removes them together with large static regions, leaving only fragments of the scene.
This trade-off persists even on RobustNeRF, on which VGTW is fine-tuned (\cref{fig:supp_qual_robustnerf}).
Since filtering can only remove points, it cannot avoid this trade-off between residual distractors and incomplete geometry: in \cref{tab:supp_quan_others}, the default setting covers only 77.0\% of the scene, and mask-only filtering raises the coverage at the cost of higher accuracy error.
In contrast, \ourmodel completes the occluded regions instead of discarding them.

\paragrapht{Dynamic scene reconstruction methods.}
Alternatively, distractors can be treated as dynamic content, so that dynamic scene reconstruction methods can be applied and only their reconstructed static scene is taken.
We compare with two training-free methods built on 3D foundation models, Easi3R~\cite{chen2025easi3r} and VGGT4D~\cite{hu2026vggt4d}, which estimate dynamic masks from the attention of DUSt3R and VGGT, respectively, aggregated over temporal windows.
While these methods are effective on video sequences with continuous motion and small viewpoint changes, the distractors in our setting appear, disappear, or change across unordered views with large parallax.
As shown in the bottom row of each scene in \cref{fig:supp_qual_filter_dynamic}, VGGT4D often fails to separate such distractors from the static scene and retains them in the reconstruction.
Easi3R tends to misclassify static regions observed under large viewpoint changes as dynamic, leaving large holes, since its masks rely on pairwise attention without global multi-view reasoning, consistent with the observation in~\cite{pan2026visual_vgtw}.
Accordingly, both methods yield higher errors than \ourmodel in \cref{tab:supp_quan_others}, with Easi3R covering 95.2\% of the scene while incurring the highest geometry errors.
In contrast, \ourmodel jointly reasons over all views without temporal assumptions, implicitly identifying distractors as cross-view inconsistencies and completing the occluded regions from other views.

\paragrapht{Detect-then-inpaint pipelines.}
Instead of leaving the removed regions empty, one can fill masked distractor regions via 2D inpainting before reconstruction or via mask-guided 3D inpainting.
We compare with MVInpainter~\cite{cao2024mvinpainter} followed by DA3~\cite{lin2025depth} reconstruction, as well as FreeInpaint~\cite{pan2026pose_freeinpaint}, a feed-forward 3D inpainting model that directly predicts clean geometry from masked views.
To isolate inpainting from detection errors, we provide both methods with our annotated distractor masks (\cref{sec:supp_eval}), an advantage unavailable to \ourmodel, which requires no masks.
As shown in \cref{tab:supp_quan_others}, these methods are competitive in depth and completeness, but \ourmodel achieves the lowest accuracy and Overall point-map errors without any masks.
Qualitatively, the top row of each scene in \cref{fig:supp_qual_inpainting_gs} shows that the inpainted regions often contain residual distractors or blurry content.
Since the occluded content is inferred rather than recovered from observations, plausible inpainting does not guarantee correct surface placement, whereas \ourmodel recovers it from views that actually observe it.

% Table 16
\begin{table}[t]
\centering
\caption{\textbf{Comparison with distractor-free 3DGS methods for novel-view synthesis on RealX3D~\cite{liu2026realx3d}.}
Runtime (s) is reported per group and split into preparation (Prep.),
reconstruction (Recon.), and output generation (Output).
For Ours, Prep.\ denotes feature encoding and Recon.\ denotes flow completion.
Output denotes rendering for 3DGS methods and source plus additional
joint-view decoding for Ours. Overall is in cm, and PSNR is in dB.
\legendbox{bestcell}{Best} and
\legendbox{secondcell}{second-best} results are shaded.}
\label{tab:supp_runtime_nvs}
\resizebox{\linewidth}{!}{%
\begin{tabular}{l|cccc|c|cc}
\toprule
\multirow{2}{*}{Method}
& \multicolumn{4}{c|}{Runtime (s)}
& \multicolumn{1}{c|}{Point map}
& \multicolumn{2}{c}{NVS} \\
\cmidrule(lr){2-5}
\cmidrule(lr){6-6}
\cmidrule(lr){7-8}
& Total$\downarrow$
& Prep.
& Recon.
& Output
& Overall$\downarrow$
& PSNR$\uparrow$
& LPIPS$\downarrow$ \\
\midrule
SpotLessSplats~\cite{sabour2025spotlesssplats}
& 806 & 21.6 & 785 & 0.038
& 6.65
& \multicolumn{1}{|c}{\best{16.7}}
& \second{0.166} \\
DeSplat~\cite{wang2025desplat}
& \multicolumn{1}{|c}{\second{325}}
& 1.68 & 323 & 0.049
& \multicolumn{1}{|c|}{\second{6.45}}
& \multicolumn{1}{|c}{\second{16.6}}
& \best{0.165} \\
\midrule
\textbf{Ours}
& \multicolumn{1}{|c}{\best{24.97}}
& 0.45 & 21.66 & 2.85
& \multicolumn{1}{|c|}{\best{2.98}}
& 14.2 & 0.379 \\
\bottomrule
\end{tabular}%
}
\end{table}

\paragrapht{Distractor-free 3DGS methods.}
Distractor-free 3DGS methods handle transient objects through per-scene optimization, either by masking distractor pixels out of the training loss, as in SpotLessSplats~\cite{sabour2025spotlesssplats}, or by modeling them with separate per-view Gaussians, as in DeSplat~\cite{wang2025desplat}.
We compare \ourmodel with these two methods on the same 72 RealX3D conditions, each with ten source views and one held-out target view.
Since both methods require camera poses and an initial point cloud, they use the DA3-estimated source cameras and the same initialization of 100K DA3 points colored with the input RGB, and are optimized per scene for 30K steps without clean images or ground-truth depth.
Each method follows its official training objective; for DeSplat, only the static component is rendered.
We render depth at the source views and evaluate it and its unprojected point maps with the same protocol as our RealX3D evaluation.
As shown in \cref{tab:supp_quan_others}, with only ten views, per-scene optimization struggles to separate distractors from the static scene, and \ourmodel reduces the Overall point-map error by about half compared with both methods.
The bottom row of each scene in \cref{fig:supp_qual_inpainting_gs} shows that both methods produce noisy geometry with floating artifacts, whereas \ourmodel recovers clean and complete geometry without any per-scene optimization.

\Cref{tab:supp_runtime_nvs} further compares runtime and novel view synthesis.
Without per-scene optimization, \ourmodel processes each group in 25\,s, $13\times$ and $32\times$ faster than DeSplat and SpotLessSplats, which spend several minutes on optimization.
In exchange, both 3DGS methods achieve higher NVS quality and render a new view almost instantly once optimized, since they directly fit an explicit photometric representation to each scene.
In contrast, \ourmodel decodes the target view from the completed features through its NVS branch, which, as discussed in \cref{sec:supp_target_cond}, serves as an auxiliary objective for cross-view geometry rather than for photorealistic rendering.
Thus, \ourmodel is better suited for fast and accurate geometry recovery from sparse, distractor-contaminated captures, while per-scene 3DGS remains preferable when high-fidelity rendering from many viewpoints is required.

% ----------------------------------------------------------------------------
\section{Additional Qualitative Results}
\label{sec:supp_qual}
\begin{figure*}[t]
  \centering
  % Previous (uncompressed original): \includegraphics[width=0.9\linewidth]{asset/Supp_Fig19_qual_realx3d_baselines.pdf}
  \includegraphics[width=0.9\linewidth]{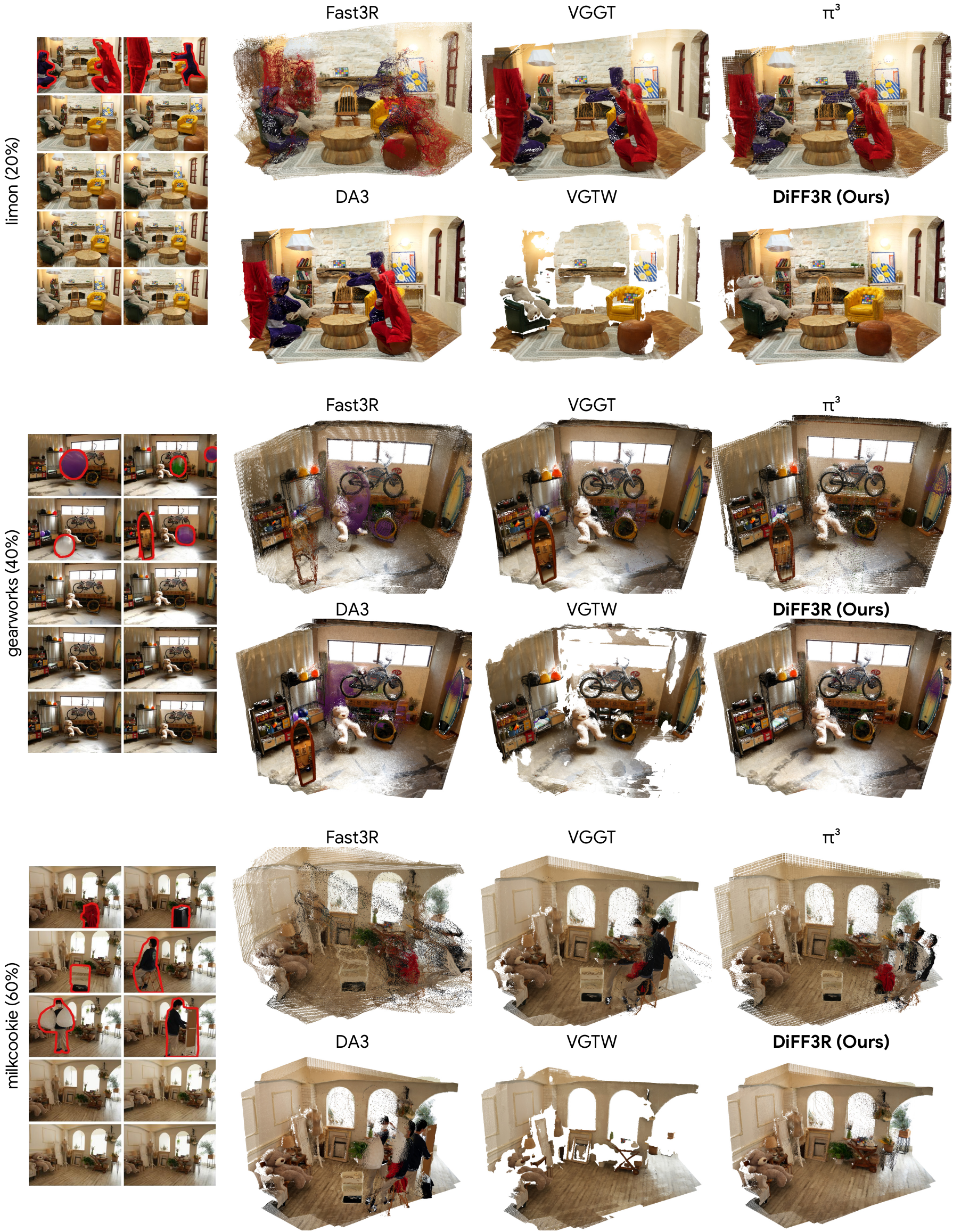}
  \caption{\textbf{Qualitative comparison on RealX3D~\cite{liu2026realx3d}.}
We show scenes with distractor ratios of 20\%, 40\%, and 60\%, with all ten input views on the left and distractor regions outlined in red.
Baselines either retain distractors as floating geometry or, as in VGTW, remove them at the cost of large static regions.
In contrast, \ourmodel removes distractors and completes the occluded regions.}
\label{fig:supp_qual_realx3d}
\end{figure*}

\begin{figure*}[t]
  \centering
  % Previous (uncompressed original): \includegraphics[width=0.9\linewidth]{asset/Supp_Fig20_qual_onthego_baselines.pdf}
  \includegraphics[width=0.9\linewidth]{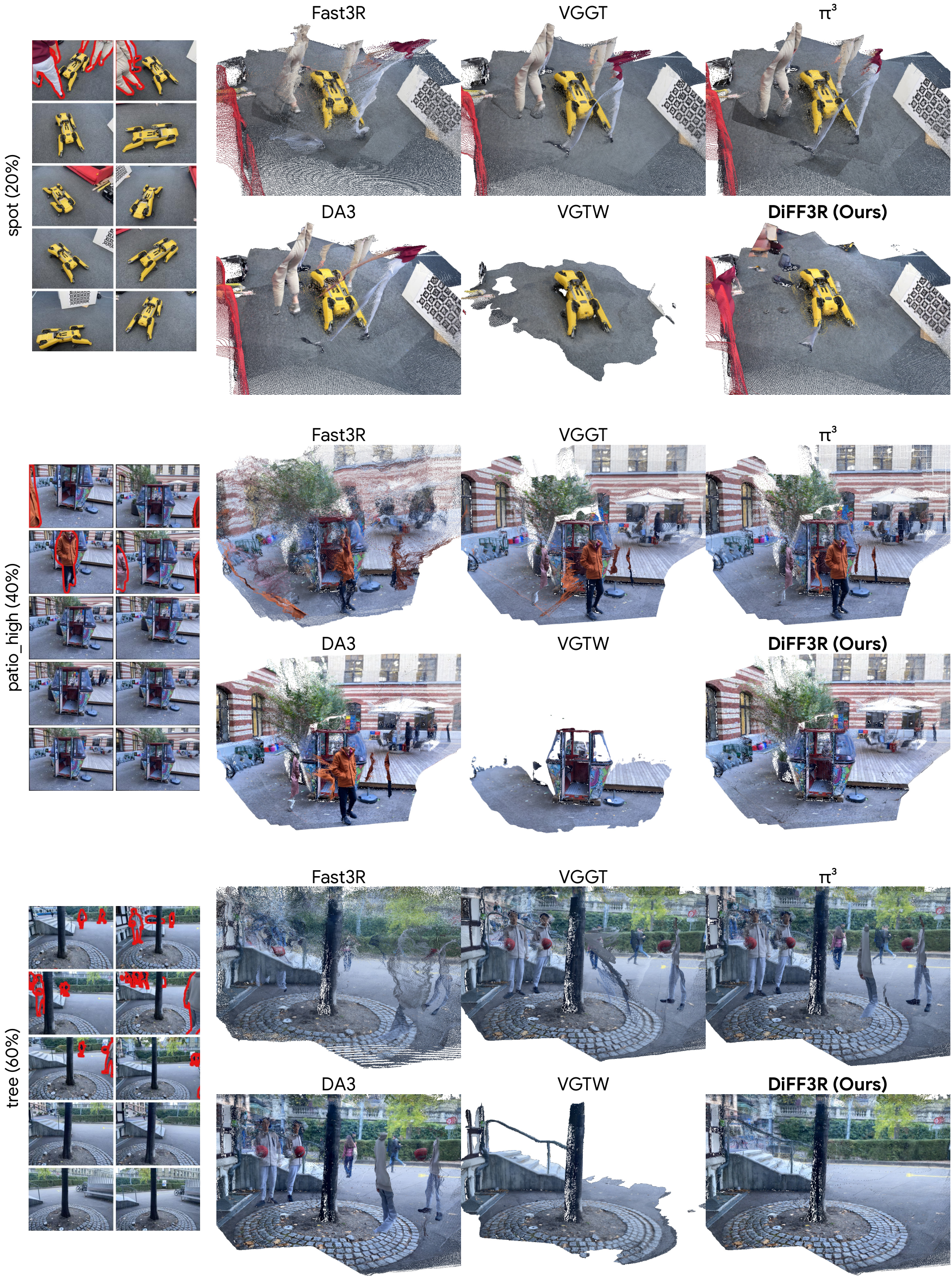}
  \caption{\textbf{Qualitative comparison on NeRF On-the-go~\cite{ren2024nerf_onthego}.}
We show scenes with distractor ratios of 20\%, 40\%, and 60\%, with all ten input views on the left and distractor regions outlined in red.
Baselines either retain distractors as floating geometry or, as in VGTW, remove them at the cost of large static regions.
In contrast, \ourmodel removes distractors and completes the occluded regions.}
\label{fig:supp_qual_onthego}
\end{figure*}

\begin{figure*}[t]
  \centering
  % Previous (uncompressed original): \includegraphics[width=0.89\linewidth]{asset/Supp_Fig21_qual_robustnerf_baselines.pdf}
  \includegraphics[width=0.89\linewidth]{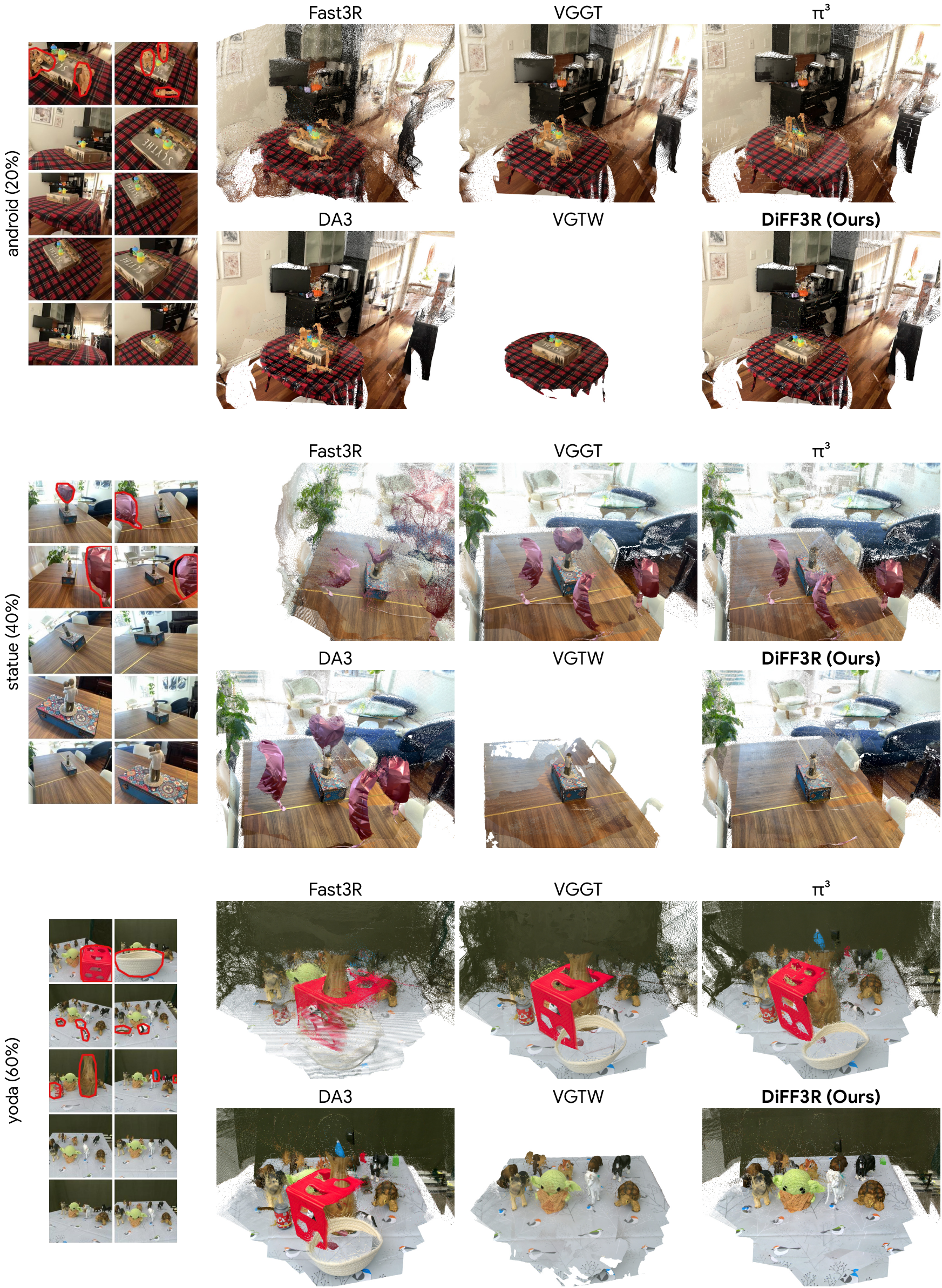}
  \caption{\textbf{Qualitative comparison on RobustNeRF~\cite{sabour2023robustnerf}.}
We show scenes with distractor ratios of 20\%, 40\%, and 60\%, with all ten input views on the left and distractor regions outlined in red. Baselines either retain distractors as floating geometry or, as in VGTW, remove them at the cost of large static regions, even though VGTW is fine-tuned on RobustNeRF.
In contrast, \ourmodel, trained only on \ourdataset, removes distractors and completes the occluded regions.}
\label{fig:supp_qual_robustnerf}
\end{figure*}

We provide additional qualitative comparisons with feed-forward reconstruction baselines on RealX3D, NeRF On-the-go, and RobustNeRF in \cref{fig:supp_qual_realx3d,fig:supp_qual_onthego,fig:supp_qual_robustnerf}.
For each dataset, we show one scene at each distractor ratio of 20\%, 40\%, and 60\%.
Across all datasets and ratios, the baselines reconstruct distractors as part of the scene or lose static regions, whereas \ourmodel consistently removes distractors and completes the occluded regions.

\section{Limitations}
\label{sec:supp_limitations}

\ourmodel completes distractor-occluded regions by retrieving static content from other views, and therefore cannot recover regions that are never observed without distractors.
As shown in \cref{fig:supp_num_views}, such regions remain incomplete when few clean observations are available, and generating plausible content for entirely unobserved regions would require additional generative priors.
For the same reason, objects that remain at the same location in all input views are indistinguishable from static content and are reconstructed as part of the scene.
While \ourmodel recovers accurate geometry in the occluded regions, the restored RGB in these regions can be blurry, and novel views synthesized far from the source cameras degrade noticeably (\cref{sec:supp_target_cond}).
Moreover, \ourmodel inherits the failure modes of the frozen DA3 encoder, and is trained only on \ourdataset, where articulated or deformable distractors and large outdoor scenes are underrepresented.
Finally, although adaptive inference reduces the runtime by $3.7\times$, flow-based completion with global attention across views remains slower than single-pass feed-forward reconstruction.

\onecolumn\twocolumn

\end{document}